\def\ASGMauthors{}
\documentclass[11pt]{article}
\ifdefined\ASGMauthors
  \usepackage[preprint]{acl}
\else
  \usepackage[review]{acl}
\fi

\usepackage{iftex}
\ifPDFTeX
  \usepackage{times}
  \usepackage[T1]{fontenc}
  \usepackage[utf8]{inputenc}
\else
  \usepackage{fontspec}
\fi

\usepackage{latexsym}
\usepackage{microtype}
\ifPDFTeX
  \usepackage{inconsolata}
\fi

\usepackage{amsmath,amsfonts,bm}

\def\eqref#1{equation~\ref{#1}}

\def\1{\bm{1}}

\DeclareMathAlphabet{\mathsfit}{\encodingdefault}{\sfdefault}{m}{sl}
\SetMathAlphabet{\mathsfit}{bold}{\encodingdefault}{\sfdefault}{bx}{n}

\usepackage{booktabs}
\usepackage{array}
\usepackage{tabularx}
\usepackage{graphicx}
\usepackage{amsmath}
\usepackage{amssymb}
\usepackage{xcolor}
\usepackage{colortbl}
\definecolor{cellbest}{HTML}{DFE1FC}
\definecolor{cellsecond}{HTML}{F1EFFE}
\definecolor{tablepurple}{HTML}{54258F}
\usepackage{multirow}
\usepackage{makecell}
\usepackage{algorithm}
\usepackage{algpseudocode}
\usepackage[skins]{tcolorbox}

\definecolor{caseframe}{HTML}{425EBB}
\definecolor{caseback}{HTML}{F7F8FF}
\definecolor{casetitle}{HTML}{E6E8FB}
\definecolor{roletag}{HTML}{DFE1FC}
\definecolor{roletagnew}{HTML}{F6DDF3}
\definecolor{diffadd}{HTML}{E3EAFB}
\definecolor{diffdel}{HTML}{FBE3F1}
\newtcolorbox{casebox}[1]{enhanced, colback=caseback,
  colframe=caseframe, boxrule=0.5pt, arc=2pt, left=4pt, right=4pt, top=3pt,
  bottom=3pt, fonttitle=\footnotesize\bfseries, coltitle=caseframe,
  colbacktitle=casetitle, toptitle=1.5pt, bottomtitle=1.5pt, title={#1},
  fontupper=\footnotesize, before skip=6pt, after skip=6pt}
\newcommand{\rtag}[1]{{\setlength{\fboxsep}{1.2pt}\colorbox{roletag}{\textsf{\scriptsize #1}}}}
\newcommand{\rtagnew}[1]{{\setlength{\fboxsep}{1.2pt}\colorbox{roletagnew}{\textsf{\scriptsize #1}}}}
\newcommand{\rarrow}{\,$\rightarrow$\,\allowbreak}
\newcommand{\diffline}[3]{\par\nointerlineskip\noindent{\setlength{\fboxsep}{0.6pt}%
  \colorbox{#1}{\parbox{\dimexpr\linewidth-2\fboxsep\relax}{%
  \ttfamily\scriptsize\rule[-0.55ex]{0pt}{2.3ex}#2\,#3}}}\par\nointerlineskip}
\newcommand{\dadd}[1]{\diffline{diffadd}{+}{#1}}
\newcommand{\ddel}[1]{\diffline{diffdel}{-}{#1}}
\newcommand{\dctx}[1]{\diffline{caseback}{\phantom{+}}{#1}}

\newcommand{\ph}[1]{#1}
\makeatletter
\newcommand{\res}[1]{\@ifundefined{asgm@res@#1}%
  {\textcolor{red}{\textbf{??}}}{\csname asgm@res@#1\endcsname}}
\makeatother
\input{tables/numbers.tex}

\newcommand{\callrole}{\texttt{call\_}$\langle$\textit{role}$\rangle$}

\title{ASGM: Agent System G\"{o}del Machine}

\ifdefined\ASGMauthors
\author{%
  Minxi Yan$^{1,2}$ \quad Changzhi Liu$^{3}$ \quad Yilun Liu$^{2,4,5}$ \quad Mengyue Wang$^{2}$ \quad
  Zefeng Wang$^{2,5}$ \\
  \textbf{Sikuan Yan}$^{2,5}$ \quad \textbf{Xiaowen Ma}$^{6}$ \quad  \textbf{Zixuan Cao}$^{2}$ \quad \textbf{Yunpu Ma}$^{2,4,5,6,*}$ \\
  $^{1}$The Chinese University of Hong Kong \quad 
  $^{2}$Ludwig Maximilian University of Munich \\
  $^{3}$University of Electronic Science and Technology of China \quad
  $^{4}$Personal World Labs\\
  $^{5}$Munich Center for Machine Learning \quad 
  $^{6}$Technical University of Munich \\
  {\normalfont\small \texttt{yanmx8@gmail.com} \quad \texttt{cognitive.yunpu@gmail.com}} \qquad
  {\normalfont\small $^{*}$Corresponding author}}
\else
\author{Anonymous authors\\Paper under double-blind review}
\fi

\begin{document}
\nolinenumbers

\maketitle

\begin{abstract}
Recursive self-improvement (RSI) enables agents to improve their own capabilities, 
yet how agents organize and collaborate in existing multi-agent systems (MAS) remains largely determined by external manual or query-specific designs. 
We introduce the Agent System
G\"{o}del Machine (ASGM), a paradigm that makes a complete MAS the unit of
open-ended self-improvement. 
Guided by execution feedback and experience shared across evolutionary lineages, ASGM enables a MAS to dynamically modify its role composition, coordination policies, and individual agent capabilities. 
Experiments across three benchmarks and three model backbones show that ASGM consistently improves upon its initial system, with performance gains of up to 65.4\%.
The evolved MAS autonomously discovers new specialized roles and reorganize collaboration patterns, reducing coordination and task-verification failures.
Ablations confirm that allowing organizational evolutions accounts for the largest share of the gains, and some acquired improvements can further generalize across models and benchmarks.
These findings highlight organizational structure as a promosing dimension for RSI, extending the scope of agentic evolution to collective intelligence.
\end{abstract}

\section{Introduction}
\label{sec:intro}

\begin{figure*}[t]
\centering
\includegraphics[width=\textwidth]{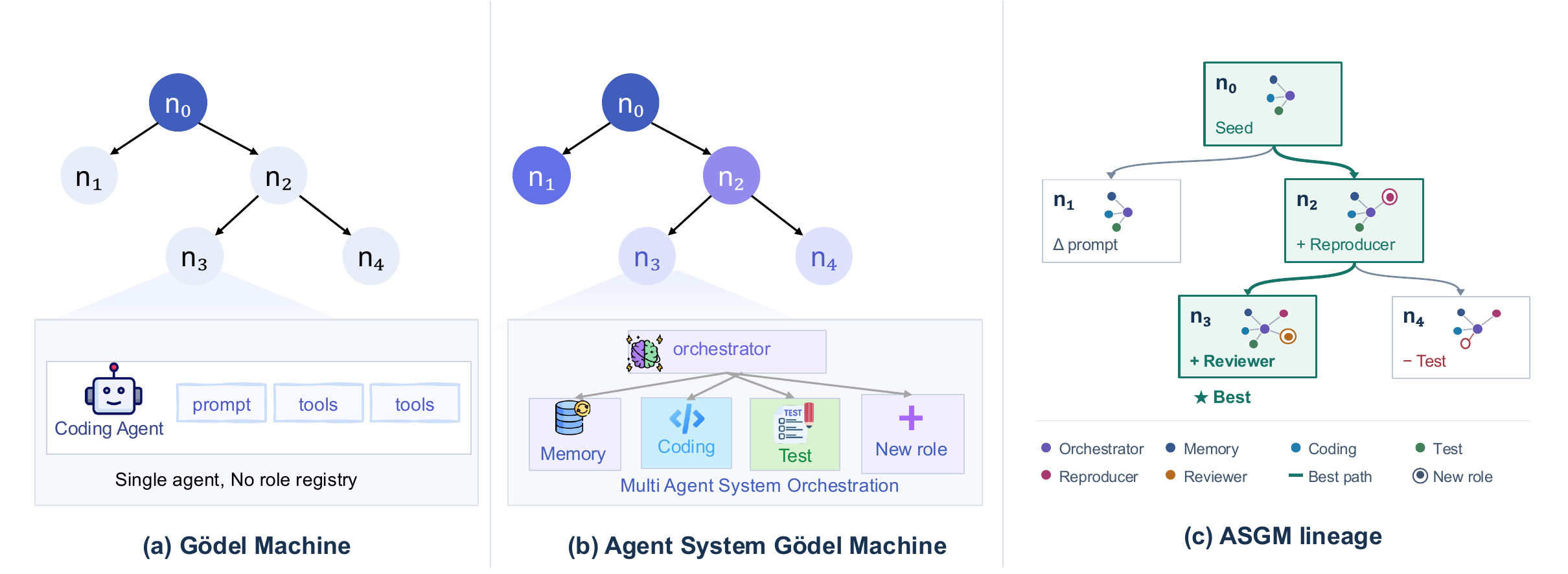}
\caption{ASGM changes the object of search, not the outer loop. Both families
sample a parent, let it edit its own source, and admit children by an external
evaluator; only ASGM makes that source a complete multi-agent system, so a
successful self-edit can add a role or change how roles are sequenced.}
\label{fig:teaser}
\end{figure*}

Recursive self-improvement (RSI) represents a paradigm in which intelligent systems improve their own problem-solving capabilities by modifying the mechanisms underlying their behavior \citep{godelmachine2003,godelagent2024}.
Recent advances have translated this principle into practical language model-based agents that iteratively modify their own implementations through open-ended exploration and empirical evaluation \citep{sweagent2024,dgm2026,hgm2026}.
Subsequent studies have further enhanced this process through more effective evolutionary search, cross-lineage experience sharing, and self-modification of the improvement mechanisms themselves \citep{mgm2026,gea2026,hyperagents2026}.
\citet{surina2026waiting} find that self-modification improves validation task performance, yet evolved editors do not consistently produce better edits than initial editors when both modify the same target harnesses. This distinction motivates a complementary question: which parts of an agent system should be editable to improve task performance? Prior work has focused primarily on individual agents and the mechanisms governing their evolution.
This limitation in the scope of self-improvement becomes important, as language model-based agents tackle  increasingly complex tasks involving heterogeneous capabilities, such as information gathering, reasoning, action execution, and outcome verification \citep{sweagent2024,deepplanning2026}.
Multi-agent systems (MAS) has offered a complementary paradigm for addressing this by distributing responsibilities among specialized agents and coordinating their interactions \citep{metagpt2024,maas2025}.
In this setting, system performance depends not only on the capabilities of individual agents but also on how these capabilities are organized and coordinated.


Recent MAS approaches have explored automated discovery of agent architectures and workflows \citep{adas2025,aflow2024,maas2025,evomas2026}, as well as the dynamic adaptation of agent roles and collaboration structures to individual tasks \citep{metagen2026,mas22026}.
However, automatically constructing or adapting an organization for specific tasks is conceptually distinct from enabling an organization to recursively improve \emph{itself} across successive generations.
Existing RSI approaches restricting self-improvement to individual agents leaves the organizational mechanisms underlying collective performance outside the scope of evolution, despite empirical evidence that coordination and verification constitute major sources of failure in MAS \citep{mast2025}.
This distinction motivates  us to study whether an open-ended RSI can operate at the level of an entire MAS, improving not only its constituent agents but also the organizational structure through which their collective capabilities emerge.

We propose the \textbf{Agent System G\"{o}del Machine (ASGM)} (Figure~\ref{fig:teaser}). 
ASGM extends RSI to search over the organization of work and gives MAS a persistent, externally evaluated path to improve that organization, in which the system that will inherit each change is also the system that
implements it.

Three design choices make this work. First, an organization can only evolve if
it is explicit and cheap to change. Each node therefore has an Orchestrator
that only routes and a Role Registry from which the Orchestrator's actions are
generated, so registering a role is enough to make it callable, and a single
self-edit can add, retire, or redefine a role. Second, self-improvement must
stay attributable. A fixed Meta Agent diagnoses the parent from its benchmark
evidence and a persistent Evolution Memory and writes a self-improvement task,
but it never edits code; the parent implements the task on a copy of its own
source, so a failed child points either to a wrong diagnosis or to a wrong
implementation. Third, two multi-agent systems can fail in the same way for
structurally different reasons. ASGM gives each node a structural fingerprint
and, for each selected parent, forms an Evolution MAS Group of nodes that share
its failure but are built differently; their contrast shows which structural
change addressed that failure elsewhere.

We study three research questions. \textbf{RQ1 (Effectiveness):} under a
matched budget, does evolving the organization improve task performance over
the seed, external design search, and multi-agent evolution with a fixed
organization? \textbf{RQ2 (Organization):} does evolution change which roles
exist and how the Orchestrator uses them, rather than only their prompts?
\textbf{RQ3 (Transfer):} does an evolved system keep its gain under another
backbone or benchmark? Our central finding is that the organization of an
agent system is itself worth evolving. On Polyglot-60, ASGM reaches the best
score under all three backbones, up to 38.3 points above its seed. Its evolved
systems register roles the seed never had, such as a Reproducer that turns
requirements into checks and a Checker that verifies a plan's global
constraints, and freezing the Role Registry or the Orchestrator removes the
largest share of the gain. We make three contributions:

\begin{itemize}
  \item We introduce ASGM, which makes a complete multi-agent system, including
  its Orchestrator and Role Registry, the evolvable node in an open-ended
  lineage; role composition and collaboration structure can therefore emerge
  through search.
  \item We develop mechanisms for organizational search: a routing-only
  Orchestrator whose actions follow from the registry, a fixed Meta Agent that
  diagnoses but does not edit, Evolution MAS Groups that share evidence across
  structurally different nodes with similar failures, and structural novelty
  in parent selection.
  \item We evaluate ASGM on SWE-bench Verified-60, Polyglot-60, and
  DeepPlanning with three backbones. We find improved task performance and
  newly discovered roles and collaboration patterns, and use ablations,
  transfer experiments, and case studies to identify the sources of the gains.
\end{itemize}

\section{Related Work}
\label{sec:related}

\subsection{Self-Improving Agents}

G\"{o}del Agent \citep{godelagent2024} made an agent's own logic editable at run
time, and DGM \citep{dgm2026} added the archive-and-self-edit loop that later
work inherits: a parent sampled from an archive of agents edits its own
codebase, and an external evaluator scores the child. Later methods change how
this loop spends its budget. HGM \citep{hgm2026} expands nodes by clade
metaproductivity, since a node's current score is a poor estimate of the quality
of its descendants; MGM \citep{mgm2026} conditions the edit on comparative
evidence, including cross-lineage hybridization of two agents on a task neither
has solved; GEA \citep{gea2026} shares experience across a parent group; and
SICA \citep{sica2025}, Ouroboros \citep{ouroboros2026} and HELIX
\citep{helix2026} add review gates or co-evolve the model and its harness.
Hyperagents \citep{hyperagents2026} move along a different axis, merging the
task agent and the meta agent into one editable program so that the procedure
generating future modifications is itself modifiable.
\citet{surina2026waiting} isolate editor ability by having initial and evolved
editors modify the same target harnesses under matched conditions. Across five
models and three benchmarks, self-modification improves validation performance,
but the evolved editors show no consistent advantage in edit quality. ASGM
studies organizational edits as a source of task performance gains, using
ablations of role and routing evolution (Sec.~\ref{sec:rq4}).
Other work accumulates
reusable skills or tests without changing the agent architecture
\citep{socraticswe2026,codeskill2026,ace2026,liveswe2026}. Across this line, a
node is a single agent \citep{secasurvey2026,siasurvey2026}. In these
representations, role composition and routing are not explicit, first-class
search variables, even though a sufficiently general code edit could implement
them. ASGM keeps the outer loop and makes a complete multi-agent system,
including those organizational choices, the node being evolved.
Unlike Hyperagents, it keeps the Meta Agent fixed, so that a failure of
diagnosis stays distinguishable from a failure of implementation
(Sec.~\ref{sec:loop}).

\subsection{Automated Design of Multi-Agent Systems}

A second line searches over the design of multi-agent systems. Following ADAS
\citep{adas2025} and MetaGPT \citep{metagpt2024}, AFlow \citep{aflow2024}
searches code-represented workflows with Monte Carlo tree search, MaAS
\citep{maas2025} optimizes a distribution over architectures from which a
query-specific system is sampled, and SwarmAgentic \citep{swarmagentic2025}
synthesises both the agent set and the collaboration structure from scratch.
Meta-Team \citep{metateam2026}, TPGO \citep{tpgo2026}, MetaGen
\citep{metagen2026}, MANTA \citep{manta2026}, EvoMAS \citep{evomas2026}, HERA
\citep{hera2026}, SEMAG \citep{semag2026}, TheBotCompany
\citep{thebotcompany2026} and CORAL \citep{coral2026} evolve roles, prompts,
topology or workflows from execution feedback, and harness-evolution methods
optimize the software layer around a frozen model
\citep{ahe2026,harnesscompass2026,tthe2026,flowevo2026}. SERO \citep{sero2026}
further requires every committed change to preserve a set of structural
contracts. These works establish that roles, orchestration and harnesses are
worth optimizing, but they differ from ASGM in two respects. First, the
collaboration order is often fixed before execution: SwarmAgentic, for
instance, compiles its workflow into a function that names one role per step,
whereas an ASGM Orchestrator chooses the next role at every step from the state
accumulated so far. Second, the edits are produced by an optimizer outside the
system being optimized, and are not archived as executable snapshots that a
parent later edits with its own roles. ASGM supplies this missing contract and
enforces SERO's concern mechanically as the modification boundary of
Table~\ref{tab:boundary}.

\section{Preliminaries}
\label{sec:prelim}

ASGM combines externally evaluated tasks, orchestrated multi-agent systems,
and G\"{o}del-style self-improvement. In the method, each archived system is
called a \emph{node}; it contains an Orchestrator, a Role Registry, shared
tools, and a task workspace. We first define the task score and the components
of an orchestrated system, then describe how nodes enter and change within the
lineage.

\paragraph{Tasks and evaluation.}
A benchmark provides tasks $x$ and an external evaluator $E(x, y) \in \{0, 1\}$
that decides whether an output $y$ solves $x$; the system under study can never
call $E$. The score of a system $n$ on a task split $\mathcal{D}$ is
\begin{equation}
a(n; \mathcal{D}) = \frac{1}{|\mathcal{D}|} \sum_{x \in \mathcal{D}} E\bigl(x, n(x)\bigr).
\label{eq:score}
\end{equation}
Each benchmark has a selection split $\mathcal{D}^{\mathrm{sel}}$ used during
search and, where available, a post-evaluation split $\mathcal{D}^{\mathrm{post}}$
that search never sees. We write $a_n = a(n; \mathcal{D}^{\mathrm{sel}})$.

\paragraph{Orchestrated multi-agent systems.}
A Role Registry $\mathcal{R}$ is a set of roles; a role $r = (\pi_r, G_r)$ is an
LLM worker with prompt policy $\pi_r$ and tool grant $G_r \subseteq \mathcal{T}$,
where $\mathcal{T}$ is the set of shared tools. Solving a task starts from the
workspace state $s_0 = x$. At step $k$ the Orchestrator $\mathcal{O}$ chooses an
action from
\begin{equation}
\begin{aligned}
u_k &\sim \mathcal{O}(\cdot \mid s_k, \mathcal{R}), \\
\mathcal{U}(\mathcal{R}) &= \{(r, q) : r \in \mathcal{R}, q \in \mathcal{Q}\} \cup \{\textsc{stop}\},
\end{aligned}
\label{eq:orch}
\end{equation}
where $q$ is a natural-language subtask. If $u_k = (r, q)$, role $r$ runs with
the tools in $G_r$ and returns a report $o_k$, and
$s_{k+1} = s_k \oplus (r, q, o_k)$. The episode ends at \textsc{stop} or after
$K$ steps, and the output $y$ is read from the final state. The role sequence
$r_1, r_2, \dots$ is therefore decided at run time, and because
$\mathcal{U}(\mathcal{R})$ is generated from $\mathcal{R}$, registering a role
enlarges the Orchestrator's action space without any other change.

\paragraph{G\"{o}del-style self-improvement.}
Open-ended self-improvement keeps an archive $\mathcal{A}_t$ of scored
systems, which we call \emph{nodes}, starting from $\mathcal{A}_0 = \{n_0\}$. Generation $t$ selects parents
$P_t \subseteq \mathcal{A}_t$; each parent $p$ receives a self-improvement task
$\tau_p$ and solves it on a copy of its own source, producing a child
$c = p(\tau_p; \mathrm{clone}(p))$. Children that pass an admission check are
scored and added, $\mathcal{A}_{t+1} = \mathcal{A}_t \cup C_t$. After $T$
generations the run reports
\begin{equation}
\hat{n} = \arg\max_{n \in \mathcal{A}_T} a_n,
\label{eq:report}
\end{equation}
and evaluates $\hat{n}$ once on the held-out split, $a(\hat{n}; \mathcal{D}^{\mathrm{post}})$.
The source of a system splits into an evolvable part $\Theta$ and a protected
part $\Pi$ that holds the evaluator and the search machinery
(Table~\ref{tab:boundary}); a child whose diff $\Delta(p, c)$ touches $\Pi$ is
never admitted. DGM and its successors instantiate this loop with a single
coding agent as $n$ \citep{dgm2026,hgm2026}. ASGM keeps the loop and makes $n$
an orchestrated multi-agent system, so that $\mathcal{R}$ and $\mathcal{O}$ lie
in $\Theta$.

\section{Method}
\label{sec:method}

\begin{figure*}[t]
\centering
\includegraphics[width=\textwidth]{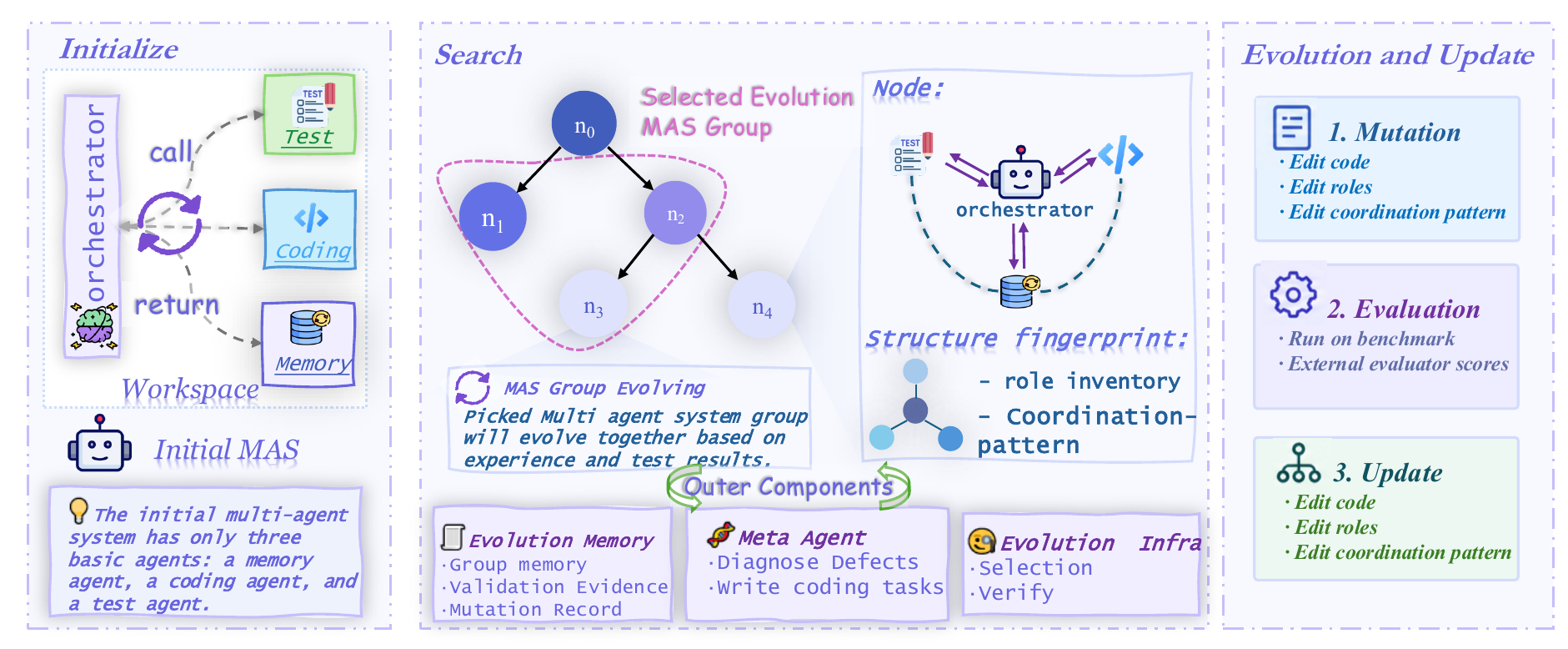}
\caption{Overview of ASGM. \textbf{Initialize}: the seed multi-agent system has
an Orchestrator and three roles (Memory, Coding, Test) sharing a workspace.
\textbf{Search}: each node in the archive is a multi-agent system described by a
structure fingerprint, and a selected group of nodes evolves together, supported
by the Evolution Memory, the Meta Agent, and the evolution infrastructure.
\textbf{Evolution and Update}: children are produced by editing code, roles, and
the coordination pattern, then scored by an external evaluator on the benchmark
before being added back to the archive.}
\label{fig:method}
\end{figure*}

The preliminaries introduced a node as an archived system in the
self-improvement lineage. ASGM keeps that lineage loop but makes each node a
complete, executable multi-agent system.
Figure~\ref{fig:method} summarizes the method. Section~\ref{sec:node} describes
a node and the seed, Section~\ref{sec:group} how parents are chosen, and
Section~\ref{sec:loop} how a parent modifies itself; Appendix~\ref{app:algo}
gives the pseudocode.

\subsection{Initialization}
\label{sec:node}

A node $n = (\mathcal{O}, \mathcal{R}, \mathcal{T}, \mathcal{W})$ is an
executable snapshot of a multi-agent system (Appendix Figure~\ref{fig:node}): an
Orchestrator $\mathcal{O}$, a Role Registry $\mathcal{R}$, shared tools
$\mathcal{T}$, and the code that manages a Task Workspace $\mathcal{W}$. The
snapshot is a directory with its own version history, so a child is a diff
against its parent and any node can be re-run unchanged. The Orchestrator only
routes, following Eq.~\ref{eq:orch}; each role is a bounded worker whose
structured report is written to the workspace for later roles to use.
Implementation details are given in Appendix~\ref{app:node}.

The seed registers three roles: a Memory Agent that gathers evidence, a Coding
Agent that applies changes, and a Test Agent that runs internal checks. Success
on a task is decided only by an external evaluator, which no role can call.
ASGM keeps two memories with different lifetimes. The Task Workspace holds the
state of one attempt and is discarded when the attempt ends. The Evolution
Memory is an append-only record of every attempted mutation across the lineage,
including rejected and failed ones, and it starts empty. Keeping them apart
prevents a node from storing facts about a benchmark task and retrieving them in
a later generation, which would look like a capability gain.
\label{sec:memories}

Every node, the seed included, is scored by the external evaluator and then
diagnosed by the Meta Agent $\mathcal{M}$ from its benchmark evidence $e_n$:
\begin{equation}
(\phi_n, \hat{\kappa}_n) = \mathcal{M}_{\mathrm{diag}}(e_n).
\label{eq:diag}
\end{equation}
The failure label $\phi_n$ comes from a closed vocabulary (for example, an empty
patch, a budget exhausted before finishing, or a registered role that is never
called), and $\hat{\kappa}_n \subseteq \mathcal{K} = \{\mathrm{A}1, \dots,
\mathrm{A}4\}$ names the parts of the system that should change:
role composition (A1), routing and scheduling (A2), communication and context
(A3), and tools and system assembly (A4). A node without sufficient evidence
stays unlabelled. The diagnosis does not propose a modification; that happens
only after the node has been selected as a parent.

\subsection{Parent Selection}
\label{sec:group}

\paragraph{Structural fingerprint.}
Scores alone cannot distinguish two systems that perform similarly but are
organized differently. Each scored node therefore carries a structural
fingerprint $F(n) = (F^1_n, F^2_n, F^3_n)$: its role set $\mathcal{R}_n$, its
role--tool grants $\{(r, g) : r \in \mathcal{R}_n, g \in G_r\}$, and the set of
role-to-role transitions $(r_k, r_{k+1})$ actually observed while it solved
benchmark tasks. With the Jaccard distance
$J(X, Y) = 1 - |X \cap Y| / |X \cup Y|$,
\begin{equation}
\begin{aligned}
d(n, m) &= \tfrac{1}{3} \textstyle\sum_{j=1}^{3} J\bigl(F^j_n, F^j_m\bigr), \\
\nu_n &= \min_{m \in \mathcal{A}_t \setminus \{n\}} d(n, m),
\end{aligned}
\label{eq:fingerprint}
\end{equation}
so $\nu_n$ is the structural novelty of $n$ within the archive.

\paragraph{Selecting anchors.}
Anchor parents are sampled from the whole archive with weight
\begin{equation}
w_n = \frac{\sigma\!\left(10\,(a_n - 0.5)\right)}{1 + c_n}\,\bigl(1 + \lambda\,\nu_n\bigr),
\label{eq:selection}
\end{equation}
where $\sigma$ is the logistic function, $a_n$ is the node's accuracy
(Eq.~\ref{eq:score}), and $c_n$ its number of children. The first
factor prefers strong nodes but discounts heavily expanded ones. The second gives
structurally unusual systems some chance to be explored before their
reorganization is reflected in the score; it rescales the score-based weight
without replacing it, and $\lambda = 0$ disables it. Anchors within one
generation are distinct, and each produces one child.

\paragraph{Evolution MAS Group.}
Two multi-agent systems can fail in the same way for structurally different
reasons. After the anchors are chosen, ASGM therefore forms an Evolution MAS
Group around each anchor $n^\star$ from the scored nodes $m \in \mathcal{A}_t$
that share its failure label but are built differently,
\begin{equation}
\mathcal{G}(n^\star) = \{ m : \phi_m = \phi_{n^\star},\ d(m, n^\star) > 0 \},
\label{eq:group}
\end{equation}
ranked by $g_m = (1 - \beta)\, a_m + \beta\, d(m, n^\star)$ with $\beta = 0.5$.
Ranking by distance alone would put the most broken but oddly built system
first, and ranking by score alone would return to the nodes that selection
already prefers. Child slots not used by anchors go to group members in
round-robin order, and fall back to ordinary sampling when no group member
exists. Groups do not add budget: they only change which parents fill a
generation, so that one failure mechanism is attacked from several
organizations at once.

\subsection{Self-Modification}
\label{sec:loop}

\paragraph{Proposing a task.}
For each selected parent $p$, the Meta Agent writes a self-improvement task
\begin{equation}
\tau_p = \mathcal{M}_{\mathrm{task}}\bigl(e_p, F(p), \mathcal{H}_t[\phi_p], X_{\mathcal{G}(p)}\bigr),
\label{eq:task}
\end{equation}
from the parent's evidence and fingerprint, the entries $\mathcal{H}_t[\phi_p]$
of the Evolution Memory recorded under the same failure, and the experience
$X_{\mathcal{G}(p)}$ of its top three group members: fingerprint contrasts with
the parent, the best recorded mutation for each category, and a shared board of
recent attempts, including failed ones. The Meta Agent is text-only and never
edits code.

\paragraph{Modifying itself.}
The parent's snapshot is cloned, and the parent agent system solves the
self-improvement task on that clone with its own Orchestrator, roles, and tools.
Whatever collaboration pattern the parent has evolved is therefore also the
pattern that writes the next child.

\paragraph{Validating, scoring, and archiving the child.}
A child $c$ is admitted only if
\begin{equation}
\mathbb{I}\bigl[\Delta(p, c) \cap \Pi = \emptyset\bigr] \cdot \mathbb{I}\bigl[\mathrm{smoke}(c)\bigr] = 1,
\label{eq:admit}
\end{equation}
that is, its diff leaves the evolution engine, the Meta Agent, and the evaluator
untouched (Table~\ref{tab:boundary}), and it imports and completes a smoke run.
When a check fails, the parent is shown the error and repairs the same change.
ASGM also computes the categories $\kappa(\Delta) \subseteq \mathcal{K}$ that
the diff actually touches; a mismatch with $\hat{\kappa}_p$ is fed back to the
repair step but is not by itself a reason to reject the child. An admitted
child is scored, fingerprinted, and diagnosed as in Section~\ref{sec:node}, and
it joins the archive even if $a_c < a_p$, since a change may only pay off
together with a later one. Every attempt, admitted or not, is appended to the
Evolution Memory,
\begin{equation}
\mathcal{H}_{t+1} = \mathcal{H}_t \cup \bigl\{(p, \phi_p, \tau_p, \Delta, \kappa(\Delta), a_c)\bigr\},
\label{eq:memory}
\end{equation}
with $a_c$ left empty for a rejected child, and the next generation begins with
parent selection.

\section{Experiments}
\label{sec:exp}

\begin{table*}[t]
\centering
\footnotesize
\setlength{\tabcolsep}{2.4pt}
\caption{Task score (\%) under matched budgets, transcribed from the reported
experiment results and rounded to one decimal place. Seed is generation~0 without
evolution; ADAS is external design search by a fixed meta agent; CORAL is
autonomous multi-agent evolution through shared memory. Superscripts give each
method's gain over the seed in points, and \% Impr.\ the relative gain. Within each backbone and
column group, the best cell is bold on a dark shade and the second best has a
light shade.}
\label{tab:main}
{\color{tablepurple}\renewcommand{\ph}[1]{#1}
\begin{tabular}{@{}lcccccccccccc@{}}
\arrayrulecolor{black}
\toprule
 & \multicolumn{4}{c}{\textcolor{black}{SWE-Verified-60}} & \multicolumn{4}{c}{\textcolor{black}{Polyglot-60}} & \multicolumn{4}{c}{\textcolor{black}{DeepPlanning}} \\
\cmidrule(lr){2-5}\cmidrule(lr){6-9}\cmidrule(lr){10-13}
\textcolor{black}{Backbone} & \textcolor{black}{Seed} & \textcolor{black}{ADAS} & \textcolor{black}{CORAL} & \textcolor{black}{ASGM} & \textcolor{black}{Seed} & \textcolor{black}{ADAS} & \textcolor{black}{CORAL} & \textcolor{black}{ASGM} & \textcolor{black}{Seed} & \textcolor{black}{ADAS} & \textcolor{black}{CORAL} & \textcolor{black}{ASGM} \\
\midrule
\multicolumn{13}{c}{\textit{Qwen3.8-27B}} \\
\midrule
Score & 68.3 & 70.0\textsuperscript{+1.7} & \cellcolor{cellsecond}73.3\textsuperscript{+5.0} & \cellcolor{cellbest}\textbf{75.0\textsuperscript{+6.7}} & 58.3 & \cellcolor{cellsecond}80.0\textsuperscript{+21.7} & 70.0\textsuperscript{+11.7} & \cellcolor{cellbest}\textbf{86.7\textsuperscript{+28.4}} & 26.7 & \cellcolor{cellbest}\textbf{44.4\textsuperscript{+17.7}} & 35.6\textsuperscript{+8.9} & \cellcolor{cellsecond}42.2\textsuperscript{+15.5} \\
\% Impr. & -- & $\uparrow$2.5\% & \cellcolor{cellsecond}$\uparrow$7.3\% & \cellcolor{cellbest}\textbf{$\uparrow$9.8\%} & -- & \cellcolor{cellsecond}$\uparrow$37.2\% & $\uparrow$20.1\% & \cellcolor{cellbest}\textbf{$\uparrow$48.7\%} & -- & \cellcolor{cellbest}\textbf{$\uparrow$66.3\%} & $\uparrow$33.3\% & \cellcolor{cellsecond}$\uparrow$58.1\% \\
\midrule
\multicolumn{13}{c}{\textit{Qwen3.6-35B-A3B}} \\
\midrule
Score & 70.0 & \cellcolor{cellsecond}75.0\textsuperscript{+5.0} & \cellcolor{cellbest}\textbf{76.7\textsuperscript{+6.7}} & 73.3\textsuperscript{+3.3} & 56.7 & 83.3\textsuperscript{+26.6} & \cellcolor{cellsecond}90.0\textsuperscript{+33.3} & \cellcolor{cellbest}\textbf{95.0\textsuperscript{+38.3}} & 25.6 & \cellcolor{cellsecond}36.7\textsuperscript{+11.1} & 31.1\textsuperscript{+5.5} & \cellcolor{cellbest}\textbf{41.1\textsuperscript{+15.5}} \\
\% Impr. & -- & \cellcolor{cellsecond}$\uparrow$7.1\% & \cellcolor{cellbest}\textbf{$\uparrow$9.6\%} & $\uparrow$4.7\% & -- & $\uparrow$46.9\% & \cellcolor{cellsecond}$\uparrow$58.7\% & \cellcolor{cellbest}\textbf{$\uparrow$67.5\%} & -- & \cellcolor{cellsecond}$\uparrow$43.4\% & $\uparrow$21.5\% & \cellcolor{cellbest}\textbf{$\uparrow$60.5\%} \\
\midrule
\multicolumn{13}{c}{\textit{DeepSeek-V4.1-Flash}} \\
\midrule
Score & 78.3 & \cellcolor{cellsecond}80.0\textsuperscript{+1.7} & 78.3\textsuperscript{+0.0} & \cellcolor{cellbest}\textbf{81.7\textsuperscript{+3.4}} & 81.7 & 90.0\textsuperscript{+8.3} & \cellcolor{cellsecond}93.3\textsuperscript{+11.6} & \cellcolor{cellbest}\textbf{96.7\textsuperscript{+15.0}} & 28.9 & \cellcolor{cellsecond}44.4\textsuperscript{+15.5} & \cellcolor{cellbest}\textbf{47.8\textsuperscript{+18.9}} & \cellcolor{cellbest}\textbf{47.8\textsuperscript{+18.9}} \\
\% Impr. & -- & \cellcolor{cellsecond}$\uparrow$2.2\% & $\uparrow$0.0\% & \cellcolor{cellbest}\textbf{$\uparrow$4.3\%} & -- & $\uparrow$10.2\% & \cellcolor{cellsecond}$\uparrow$14.2\% & \cellcolor{cellbest}\textbf{$\uparrow$18.4\%} & -- & \cellcolor{cellsecond}$\uparrow$53.6\% & \cellcolor{cellbest}\textbf{$\uparrow$65.4\%} & \cellcolor{cellbest}\textbf{$\uparrow$65.4\%} \\
\bottomrule
\end{tabular}
}
\end{table*}

\begin{figure*}[t]
\centering
\includegraphics[width=\textwidth]{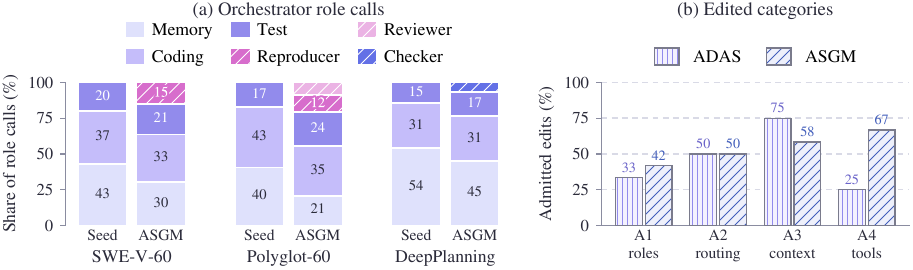}
\caption{Organization of the evolved systems with Qwen3.6-35B-A3B.
(a)~Share of Orchestrator calls to each role on benchmark tasks, for the seed
and the best ASGM node; hatched roles are absent from the seed registry.
(b)~Share of admitted ASGM children, and of ADAS designs, whose diff against the
parent (for ADAS, against the seed) touches each modification category: A1 role
composition, A2 routing and scheduling, A3 communication and context, A4 tools
and assembly. A change can touch several categories.}
\label{fig:organization}
\end{figure*}

\begin{table}[t]
\centering
\small
\setlength{\tabcolsep}{9pt}
\caption{Ablations with Qwen3.6-35B-A3B. \emph{w/o roles}: the Role Registry is
protected; \emph{w/o Orch.}: the Orchestrator is protected; \emph{w/o group}: no
Evolution MAS Groups; \emph{w/o novelty}: $\lambda = 0$ in
Eq.~\ref{eq:selection}. Superscripts give the change in points relative to the
full system.}
\label{tab:ablation}
\begin{tabular}{@{}lcc@{}}
\toprule
Variant & Polyglot & DeepPlanning \\
\midrule
Seed & 56.7\textsuperscript{$-$38.3} & 25.6\textsuperscript{$-$15.5} \\
w/o roles & 85.0\textsuperscript{$-$10.0} & 28.9\textsuperscript{$-$12.2} \\
w/o Orch. & 88.3\textsuperscript{$-$6.7} & 27.8\textsuperscript{$-$13.3} \\
w/o group & 86.7\textsuperscript{$-$8.3} & 30.0\textsuperscript{$-$11.1} \\
w/o novelty & 90.0\textsuperscript{$-$5.0} & 31.1\textsuperscript{$-$10.0} \\
\midrule
ASGM & \textbf{95.0} & \textbf{41.1} \\
\bottomrule
\end{tabular}

\end{table}

We answer the three research questions of Sec.~\ref{sec:intro}, RQ1
(effectiveness), RQ2 (organization), and RQ3 (transfer), and then ablate the
mechanisms of Sec.~\ref{sec:method} (Sec.~\ref{sec:rq4}).

\subsection{Setup}
\label{sec:setup}

\paragraph{Benchmarks.}
SWE-bench Verified-60 \citep{swebench2024} measures repository-level repair
against hidden tests. Polyglot-60 \citep{polyglot2024} covers code tasks across
multiple programming languages. DeepPlanning \citep{deepplanning2026} measures
long-horizon agentic planning under verifiable constraints, with multi-day
travel and multi-product shopping tasks that require proactive information
gathering and global budget and time constraints; we split it into a
selection set and a post-evaluation set. Each benchmark is evaluated by its own external harness;
the node receives only the task interface and cannot access the evaluator's
private checks. The selection split is frozen before evolution, while any
post-evaluation split is kept outside parent sampling and Meta diagnosis.
Split sizes are listed in Appendix Table~\ref{tab:splits}.

\paragraph{Evaluation metrics.}
For SWE-bench Verified and Polyglot, the primary metric is the percentage of
instances whose final patch passes the benchmark tests. For DeepPlanning, it is
the percentage of tasks for which the final plan satisfies the task evaluator.
The same score is used as the node accuracy $a_n$ for parent selection, and
each run reports the node with the highest selection score. To measure
organization (RQ2), we log every Orchestrator role call, the roles added to or
removed from the registry, and the modification categories (A1--A4,
Sec.~\ref{sec:node}) that each admitted child's diff actually touches; we also
score execution traces with the MAST failure taxonomy \citep{mast2025},
reporting for each category the percentage of traces without such a failure.
We also run the reported node, frozen, on the full benchmarks and on the
held-out split, and measure transfer and cost (Appendix~\ref{app:metrics}). Every
evolution configuration is run three times with different random seeds, and
Table~\ref{tab:main} reports the score for each method, backbone, and selection
benchmark; the analyses of RQ2, RQ3, and the ablations use the first run.

\paragraph{Baselines.}
\textbf{Seed} is generation~0 with no evolution. \textbf{ADAS}
\citep{adas2025} runs Meta Agent Search: a fixed meta agent repeatedly writes a
new agent system in code, conditioned on an archive of scored designs. The
designs may contain several agents, but the meta agent is never edited and a
design does not take part in producing its successor. \textbf{CORAL}
\citep{coral2026} is autonomous multi-agent evolution: several agents edit the
seed source in isolated workspaces, score each attempt with the same selection
evaluator, and coordinate only through shared memory of attempts, notes, and
skills, without predefined roles or an evolved organization. \textbf{ASGM
(ours)} evolves a complete agent system with the Orchestrator, role registry,
Evolution Memory, structural fingerprint, and Evolution MAS Group enabled. All
four methods run with the same backbone for every role (Qwen3.8-27B,
Qwen3.6-35B-A3B, or DeepSeek-V4.1-Flash), the same benchmark instances and sandbox,
and the same per-task budget. The three evolved methods also share one token
budget of \res{budget}M tokens per run (Appendix~\ref{app:cost}).

\subsection{RQ1: Does ASGM improve task performance?}
\label{sec:rq1}

Table~\ref{tab:main} compares ASGM with the seed, ADAS, and CORAL under each
backbone. These comparisons test ASGM against the implemented alternatives
described in Sec.~\ref{sec:setup}; they do not compare it with a matched
single-agent RSI system. On the 60-task selection benchmarks, ASGM performs
best on Polyglot-60 for all three backbones, reaching 86.7, 95.0, and 96.7,
respectively. Its SWE-Verified-60 results are mixed: ASGM leads for Qwen3.8-27B
(75.0) and DeepSeek-V4.1-Flash (81.7), while CORAL leads for Qwen3.6-35B-A3B
(76.7, versus 73.3 for ASGM). DeepPlanning shows a similar backbone-dependent
pattern: ASGM leads for Qwen3.6-35B-A3B (41.1), ADAS leads for Qwen3.8-27B
(44.4), and ASGM ties CORAL for DeepSeek-V4.1-Flash (47.8). Thus, the selection
results support a consistent advantage on Polyglot-60, alongside benchmark- and
backbone-specific outcomes elsewhere.

On the full benchmarks (Appendix~\ref{app:full}, Table~\ref{tab:full}), the
Polyglot pattern carries over: ASGM has the highest score under every backbone,
from 83.1 to 95.6, while the SWE-Verified and DeepPlanning results remain
backbone-dependent.

Appendix Figure~\ref{fig:lineage} shows the measured per-generation scores and archive
for the Polyglot-60 experiment. The runs include plateaus and regressions, and
the best node reaches the 95.0 selection score reported in Table~\ref{tab:main}.

\subsection{RQ2: Does the organization of the system change?}
\label{sec:rq2}

\begin{table}[t]
\centering
\footnotesize
\setlength{\tabcolsep}{4pt}
\caption{MAST evaluation on Polyglot-60: percentage of execution traces with no
failure in each MAST category (system design, inter-agent alignment, task
verification), and tokens per task.}
\label{tab:mast}
\begin{tabular}{@{}lrrrr@{}}
\toprule
& \multicolumn{3}{c}{No failure (\%) $\uparrow$} & \\
\cmidrule(lr){2-4}
System & Design & Align. & Verif. & Tok.\,(M) \\
\midrule
\multicolumn{5}{c}{\textit{Qwen3.8-27B}} \\
\midrule
Seed & 45.0 & 38.3 & 30.0 & 0.25 \\
ASGM & \textbf{66.7} & \textbf{71.7} & \textbf{60.0} & 0.22 \\
\midrule
\multicolumn{5}{c}{\textit{Qwen3.6-35B-A3B}} \\
\midrule
Seed & 68.3 & 50.8 & 55.0 & 0.21 \\
ASGM & \textbf{81.7} & \textbf{95.5} & \textbf{78.3} & 0.18 \\
\midrule
\multicolumn{5}{c}{\textit{DeepSeek-V4.1-Flash}} \\
\midrule
Seed & 80.0 & 73.3 & 70.0 & 0.16 \\
ASGM & \textbf{88.3} & \textbf{90.0} & \textbf{83.3} & 0.15 \\
\bottomrule
\end{tabular}

\end{table}

A higher score does not by itself show that search changed the multi-agent
system rather than tuned its prompts. We count a role as discovered only if the
evolved node registers it and the Orchestrator calls it on benchmark tasks.
Figure~\ref{fig:organization}a shows at least one such role on each benchmark:
Reproducer is called on SWE-Verified-60 and Polyglot-60, Reviewer on Polyglot-60,
and Checker on DeepPlanning. On Polyglot-60, Reproducer and Reviewer account
for 11.9\% and 8.9\% of ASGM's role calls, while Memory falls from 40.4\% of
seed calls to 20.8\% of ASGM calls. These counts describe use, not a causal
effect on task score; the separate knockout results are reported in
Appendix~\ref{app:knockout}.

Figure~\ref{fig:organization}b classifies each admitted design by the parts of
the system touched by its diff. Among the 12 ADAS designs, A3 communication and
context changes are most frequent (9 designs, 75.0\%); A1 role-composition
changes occur in 4 (33.3\%). Among the 12 ASGM children, A4 tools and assembly
changes are most frequent (8, 66.7\%), followed by A3 (7, 58.3\%), A2 routing
and scheduling (6, 50.0\%), and A1 (5, 41.7\%). Categories can overlap, so
these percentages need not sum to 100\%.

Scoring the execution traces with MAST (Table~\ref{tab:mast}; Appendix~\ref{app:mast}) points the
same way: with Qwen3.6-35B-A3B, the share of traces free of inter-agent
misalignment rises from
\res{mast:Qwen3.6-35B-A3B:Seed:Inter-agent misalignment}\% for the seed to
\res{mast:Qwen3.6-35B-A3B:ASGM:Inter-agent misalignment}\%, and the evolved
systems have fewer system-design and task-verification failures under every
backbone.

\subsection{RQ3: Does the evolved system transfer?}
\label{sec:rq3}

We freeze the best ASGM node evolved under one setting and run it, without
further evolution, with another backbone (on Polyglot-60) or on another
benchmark (with Qwen3.6-35B-A3B). Appendix Figure~\ref{fig:transfer} reports its gain
over the seed under the same target. Across backbones, the in-setting gains match Table~\ref{tab:main}. Transfer
varies by target: the Q3.6-evolved node matches the Q3.8 seed, while the
DeepSeek-evolved node shows a small gain on Q3.8. Across benchmarks, transfer
between SWE-Verified-60 and Polyglot-60 is stronger than transfer from either
code benchmark to DeepPlanning. The DeepPlanning-evolved node gains on Polyglot-60
and matches the seed on SWE-Verified-60.

\subsection{Ablation Study}
\label{sec:rq4}

Each ablation disables one mechanism and keeps the backbone
(Qwen3.6-35B-A3B), benchmarks, and budget fixed. \emph{W/o role evolution} adds
the Role Registry to the protected paths, so children cannot add, remove, or
redefine roles. \emph{W/o Orchestrator evolution} protects the Orchestrator's
prompt and routing code. \emph{W/o Evolution MAS Group} fills every child slot
by anchor sampling and gives the Meta Agent no group experience. \emph{W/o
structural novelty} sets $\lambda = 0$ in Eq.~\ref{eq:selection}.
Every variant loses part of the gain (Table~\ref{tab:ablation}).
Freezing the registry and freezing the Orchestrator cost the most,
\res{abl:role:drop} and \res{abl:orch:drop} points on average over Polyglot and
DeepPlanning, followed by
removing Evolution MAS Groups (\res{abl:group:drop}); removing structural
novelty costs the least (\res{abl:novelty:drop}).
The ordering is the same on Polyglot-60 and on DeepPlanning, so it is not an
artifact of one task mix. The two largest drops are exactly the edits that
stop the node from changing who does the work and how the Orchestrator calls
them. Removing Evolution MAS Groups or structural novelty leaves a system that
can still rewrite itself, which is why those variants stay above the seed
instead of giving the gain back.

\section{Conclusion}

ASGM makes a complete multi-agent system the node in a G\"{o}del-style
lineage, so its roles and orchestration evolve alongside task-solving behavior.
Our evaluations show that these changes improve task performance, while
ablations and case studies link the gains to evolved roles and routing.
Together, these findings establish organization as a productive target for
recursive self-improvement and show how multi-agent systems can improve their
coordination.
ASGM therefore makes coordination a direct, testable target of recursive
self-improvement.

\section*{Limitations}
Our evaluation covers three benchmarks with automatic evaluators and three
backbones of moderate size, all starting from one seed agent system; other seeds
or domains may lead to different organizations. ASGM lets a system edit its own
code, so every child runs in a sandbox, the evaluator is outside the editable
code, and admission is decided externally; using self-modifying systems outside
such a sandbox would need further care.
The gain is uneven across settings. On Polyglot, ASGM leads under every
backbone we tried; on SWE-bench Verified and DeepPlanning, the leading method
depends on the backbone. A frozen node transfers unevenly as well: less of the
in-setting gain remains under a new backbone, and transfer between the two code
benchmarks is stronger than transfer from either of them to DeepPlanning. Each
run expands eight generations and twenty-four children. In the Polyglot archive
of Appendix~\ref{app:lineage}, fourteen children do not improve on their parent,
and the last three gains on the best path leave the role set unchanged. The
Meta Agent and the parent-selection rule stay outside the editable node, so
search changes which roles exist and how they are called, while the procedure
that chooses the next edit stays fixed.

\section*{Ethical Considerations}

Recursive self-improvement of multi-agent systems presents both opportunities and risks.
While autonomous organizational adaptation may improve the reliability and efficiency of agent collaboration, it may also lead to unintended behaviors, exploitation of evaluation criteria, or the emergence of capabilities beyond those anticipated by system designers.
By automating the development and improvement of agentic systems, ASGM may lower the barrier to developing more capable AI systems, with corresponding societal and governance implications that merit careful consideration.

To mitigate these risks, we have maintained explicit self-modification boundaries that strictly protect the external evaluator, evolution infrastructure, and sandbox layer from modification.
All candidate systems are subject to external validation before admission, and evolutionary histories are preserved to support traceability and retrospective analysis.
Nevertheless, improved benchmark performance does not necessarily imply improved safety or alignment.

The datasets and backbone models used in our experiments may also reflect demographic, cultural, or geographic biases present in their underlying data sources, including large-scale web corpora.
We did not conduct dedicated bias, privacy, or safety audits, and potential issues in these respects may therefore remain undetected.

The proposed ASGM framework is intended for research purposes, and the authors disclaim responsibility for unintended consequences arising from inappropriate downstream use of systems developed using our approach.
Deployment beyond controlled research environments should require additional safeguards, including capability monitoring, independent safety evaluations, and appropriate human oversight.
Downstream users and deployers should always conduct task-specific fairness, privacy, and safety evaluations before any real-world deployment.

\section*{Acknowledgments}

The authors gratefully acknowledge the scientific support and HPC resources provided by the Karlsruhe Institute of Technology National High Performance Computing Center (NHR@KIT) under the NHR project 24767. 
The HoreKa supercomputer at NHR@KIT is funded by the Ministry of Science, Research and the Arts Baden-W\"urttemberg and by the Federal Ministry of Education and Research of Germany.
This work also receives support from the Munich Center for Machine Learning (MCML) and the Program of China Scholarship Council (Grant No.202508080292).
The funding bodies had no role in the design of the study, the development of methodology, the conduct of experiments, the analysis or interpretation of results, or the preparation of the manuscript.

\section*{AI Use Statement}

Generative AI tools were used to support literature discovery, software development, and language polishing during the preparation of this work.
The use of language models as integral components of ASGM and its experimental evaluation has been explicitly documented in the relevant sections of the manuscript.
The authors assume full responsibility for the scientific claims, methodological rigor, experimental results, their interpretation, and the final content of the manuscript.

\bibliography{references}

\appendix
\raggedbottom

\section{Algorithmic details}
\label{app:algo}

\subsection{Node components}
\label{app:node}

\begin{figure*}[t]
\centering
\includegraphics[width=\textwidth]{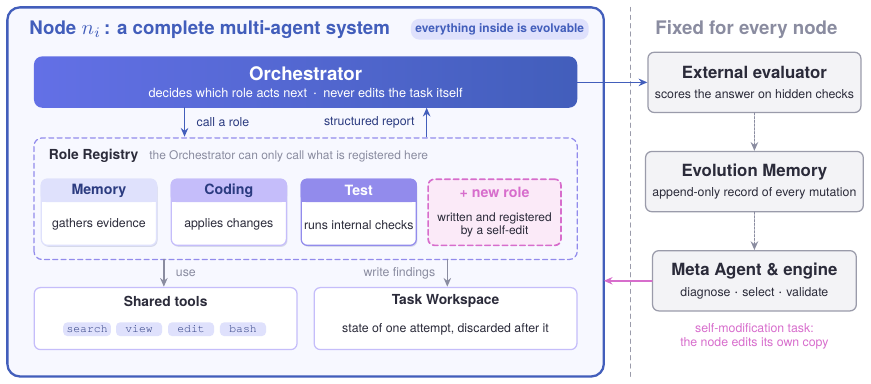}
\caption{Anatomy of one node, shown for the seed. The Orchestrator only
routes; capability lives in the registered roles. Everything inside the node
boundary can be rewritten by a self-improvement step, including the role
inventory itself: a child can register a new role (dashed card), as the
Reproducer, Reviewer, and Checker of Appendices~\ref{app:lineage}
and~\ref{app:case} were. The evaluator, the Evolution Memory, and the Meta Agent
and evolution engine are identical for every node and cannot be reached from
inside. Budgets and tool limits are given in the text.}
\label{fig:node}
\end{figure*}

\paragraph{Orchestrator: a policy over roles, not an editor.}
The Orchestrator is the only component that decides what happens next, and its
action space is deliberately two-valued: \callrole\texttt{(subtask)}, where the
role must be present and enabled in $\mathcal{R}$, or
\texttt{finish(status, summary)} with \texttt{status} in
$\{\textsc{solved}, \textsc{partial}, \textsc{failed}\}$. It has no file, shell,
or patch tool, so it cannot repair a task itself; its entire contribution is the
routing policy --- which specialist to invoke, with what instruction, and when to
stop. One step is one role invocation, at most one role per step, and an attempt
is capped at $12$ steps by default. Between steps the Orchestrator observes a
compressed digest of $\mathcal{W}$ (the truncated problem statement, a diff stat,
the accumulated findings and touched files, and the remaining budget) plus the
report returned by the role it just called. Three failure modes are handled by
the runtime rather than by prompting: a turn with no tool call is nudged at most
twice before the attempt terminates as \emph{stalled}; a transcript longer than
$60$k characters, or a context-length error, is replaced by a fresh digest; and a
role called twice with an identical subtask triggers an explicit
repetition warning. This matters for the evolution experiment, because it means a
child that produces a badly routed Orchestrator fails by scoring poorly rather
than by hanging.

\paragraph{Role Registry: the action space is data, not code.}
Every callable role is an entry in a registry file, and the Orchestrator's tool
schema is generated from that file at start-up: each enabled entry contributes
one \callrole{} action whose description carries the role's stated input/output
contract and its tool whitelist. A registry entry specifies the role name, the
description shown to the Orchestrator, the system prompt, the tool whitelist, a
logical model key, an internal turn cap, an implementation class, an enabled
flag, and free-form options such as temperature. Because the action space is
derived from data that lives inside the node, a self-improvement step can add a
role by writing its prompt and registering it --- and, symmetrically, can retire
one by disabling it. Nothing else in the system needs to change for the new role
to become reachable, which is precisely the degree of freedom that a
single-scaffold node does not have.

\paragraph{Roles: bounded workers that must report.}
Each role is a bounded ReAct-style worker \citep{react2023} with its own prompt
and whitelist, and one tool it cannot avoid: \texttt{submit\_report}, carrying a
status in $\{\textsc{ok}, \textsc{partial}, \textsc{failed}\}$, a summary, and
optionally findings, relevant files, and a suggested next step. A role's turn
ends only on that report; the registry protocol requires it, and that requirement
is fixed. \emph{How} a missing report is handled, by contrast, is evolvable, and
it is one of the places where the seed leaves the most room for evolution. A
mature system can escalate --- inject a final-turn
warning, retry the report request, and as a last resort synthesise a report
flagged \texttt{no\_report\_submitted} so that the Orchestrator always receives an
observation it can act on. Generation~0 deliberately ships without that rescue
path, so a silent worker can still cost it an attempt.
Generation~0 registers three roles that we
treat as primitive rather than as a workflow: \texttt{memory\_agent}, a read-only
explorer that compresses repository evidence (search, view, bash; $\le 12$
turns); \texttt{coding\_agent}, which applies the edit (additionally edit; $\le
16$ turns); and \texttt{test\_agent}, which runs internal checks (the same tools;
$\le 14$ turns). The Test Agent's verdict is advisory only. Success is decided by
the external evaluator, which no role can call --- an internal test that passes
buys nothing.

\paragraph{Shared tools and the sandbox.}
The seed exposes exactly four tools, and their limits are part of the evolvable
surface: \texttt{search} (regex or glob, at most $60$ hits), \texttt{view}
(read-only, at most $40$k characters), \texttt{edit} (create, insert, undo, and a
string replacement that must match exactly once), and \texttt{bash} (a sandboxed
shell, $120$\,s default timeout, output truncated to $20$k characters). Tool
results handed back to a role are truncated to $12$k characters, keeping the head
and tail and marking the elision. Polyglot tasks run on the host; SWE-bench
instances run in an Apptainer container with \texttt{--cleanenv} and no home
mount, so a patch cannot reach the evaluator or the benchmark data through the
filesystem.

\paragraph{Task Workspace.}
The \textbf{Task Workspace} is task-time state: the task specification, the
budget, a step record per role call (role, subtask, and the full report),
deduplicated findings, the list of touched files, and a scratch area. It is
created per attempt and destroyed when the attempt returns. Notably it does not
store the patch; the patch is derived on demand as a diff against the base
commit, excluding the agent's own scratch directory, so the record of what
changed cannot drift from the repository state. Its digest is aggressively
truncated ($400$ characters per summary, $4$k for the problem statement, $1.2$k
for the diff stat) because context compression is the workspace's job.

\paragraph{Evolution Memory.}
The \textbf{Evolution Memory} is lineage-time state: an append-only record, one
entry per attempted mutation, holding the node and parent identifiers, the
generation, the parent's diagnosed failure and structural fingerprint, the
mutation description, the suggested and actual modification categories, the
changed paths, the accuracy before and after, a conclusion, an outcome label in
$\{$\textsc{baseline}, \textsc{improved}, \textsc{regressed}, \textsc{neutral},
\textsc{rejected}, \textsc{failed}$\}$, and a rejection reason when applicable.
It performs no reasoning; it only stores and retrieves. At diagnosis time it is
queried for four buckets: the current lineage, other attempts already made on the
same parent, failures recorded elsewhere in the archive, and past successes.
Rejected and failed children are recorded too, which is what makes a wasted
generation informative rather than merely expensive.

\begin{table}[t]
\centering
\caption{The self-modification boundary, enforced mechanically on the child's
diff. A mutation that touches any protected path is rejected before it is ever
scored, so the measuring apparatus is identical for every node in the archive.}
\label{tab:boundary}
\small
\begin{tabular}{@{}>{\raggedright\arraybackslash}p{0.45\linewidth}%
                  >{\raggedright\arraybackslash}p{0.47\linewidth}@{}}
\toprule
\textbf{Protected (read-only)} & \textbf{Evolvable} \\
\midrule
evolution engine, Meta Agent, lineage archive & Orchestrator implementation and prompts \\
benchmark harness and benchmark data          & registry file: roles, prompts, whitelists, caps \\
LLM clients and sandbox layer                 & role implementations \\
task specification and global configuration   & Task Workspace and its digests \\
test suite and dependency pins                & shared tool implementations \\
\bottomrule
\end{tabular}
\end{table}

\subsection{Pseudocode}
\label{app:pseudocode}

Algorithm~\ref{alg:task} is the task-time loop of a single node and
Algorithm~\ref{alg:gen} is one evolution generation. The two meet at one line:
line~\ref{line:selfsolve} of Algorithm~\ref{alg:gen} invokes
Algorithm~\ref{alg:task} with the parent's own source as the repository, so the
collaboration pattern a node has evolved is also the pattern that writes its
successor.

\begin{algorithm}[t]
\caption{Task-time loop of one node.}
\label{alg:task}
\begin{algorithmic}[1]
\Require node $n = (\mathcal{O}, \mathcal{R}, \mathcal{T}, \mathcal{W})$, task $\tau$, budget $B$
\Ensure candidate patch and terminal status
\State $\mathcal{W} \gets \textsc{Workspace}(\tau, B)$, \quad $u \gets 0$ \Comment{$u$: consecutive turns with no tool call}
\While{$B$ is not exhausted}
  \State $\alpha \gets \mathcal{O}\big(\delta(\mathcal{W})\big)$ \Comment{$\delta$: statement, findings, touched files, budget left}
  \If{$\alpha = \textsc{finish}(s, \cdot)$}
    \State \Return $\big(\textsc{Diff}(\mathcal{W}),\ s\big)$
  \EndIf
  \If{$\alpha$ does not name an enabled $r \in \mathcal{R}$}
    \State $u \gets u + 1$
    \If{$u > u_{\max}$}
      \State \Return $\big(\textsc{Diff}(\mathcal{W}),\ \textsc{stalled}\big)$
    \EndIf
    \State \textbf{continue}
  \EndIf
  \State $(r, \mathrm{subtask}) \gets \alpha$, \quad $u \gets 0$
  \State $\varrho \gets \textsc{Role}_r(\mathrm{subtask}, \mathcal{W}, \mathcal{T})$ \Comment{bounded loop; ends only on \textsc{submit\_report}}
  \State $\mathcal{W} \gets \textsc{Fold}(\mathcal{W}, r, \mathrm{subtask}, \varrho)$
  \If{$\mathrm{subtask}$ repeats an earlier one for $r$}
    \State attach a repetition warning to $\varrho$
  \EndIf
  \If{transcript exceeds $h_{\max}$}
    \State restart the chain from $\delta(\mathcal{W})$ \Comment{lossless: the digest holds every summary}
  \EndIf
\EndWhile
\State \Return $\big(\textsc{Diff}(\mathcal{W}),\ \textsc{budget\_exhausted}\big)$
\end{algorithmic}
\end{algorithm}

\begin{algorithm*}[t]
\caption{One evolution generation.}
\label{alg:gen}
\begin{algorithmic}[1]
\Require archive $\mathcal{A}$, Evolution Memory $\mathcal{H}$, anchors $k$, child slots $m$, attempts $L$, repairs $J$, gate threshold $\theta$
\For{each scored $n \in \mathcal{A}$ carrying no current label}
  \State $(\phi_n,\hat{\kappa}_n) \gets \mathcal{M}_{\mathrm{diag}}(e_n)$ \Comment{Eq.~\ref{eq:diag}; label and suggested categories, no task}
  \State $F(n) \gets \textsc{Fingerprint}(n)$
\EndFor
\State $D \gets \textsc{SelectParents}(\mathcal{A}, m)$ \Comment{distinct draws, weight $w_n$ of Eq.~\ref{eq:selection}}
\State $S \gets \big[\,(n, \emptyset) \ :\ n \in D_{1:k}\,\big]$ \Comment{anchors always expand}
\For{$n^\star \in D_{1:k}$}
  \State $Q_{n^\star} \gets \mathcal{G}(n^\star)$ \Comment{Eq.~\ref{eq:group}}
  \State rank $Q_{n^\star}$ by $g_m = (1 - \beta)\, a_m + \beta\, d(m, n^\star)$ \Comment{same failure, different construction}
\EndFor
\While{$|S| < m$ \textbf{and} some $Q_{n^\star} \neq \emptyset$}
  \State take one peer from each non-empty $Q_{n^\star}$ in turn, appending $(m, n^\star)$ to $S$ \Comment{breadth over depth}
\EndWhile
\State pad $S$ from the remainder of $D$ \Comment{empty groups fall back to ordinary draws}
\For{$(p, n^\star) \in S$}
  \For{$l = 1$ \textbf{to} $L$}
    \State $X \gets \textsc{GroupExperience}(n^\star)$ \Comment{empty for an anchor}
    \State $\tau_p \gets \mathcal{M}_{\mathrm{task}}\big(e_p, F(p), \mathcal{H}[\phi_p], X\big)$ \Comment{Eq.~\ref{eq:task}; only after selection}
    \State $\Sigma \gets \textsc{Clone}\big(\textsc{Source}(p)\big)$
    \State $\pi \gets \textsc{Solve}\big(p,\ \tau_p,\ \mathrm{repo} = \Sigma\big)$ \label{line:selfsolve} \Comment{Algorithm~\ref{alg:task}}
    \State $z \gets \kappa(\pi)$ \Comment{recomputed from the child diff}
    \For{$j = 1$ \textbf{to} $J$ \textbf{while} $\textsc{Validate}(\pi)$ fails \textbf{or} $z \cap \hat{\kappa}_p = \emptyset$}
      \State $\pi \gets \textsc{Solve}\big(p,\ \textsc{Repair}(\tau_p, \mathrm{error}),\ \mathrm{repo} = \Sigma\big)$ \Comment{same change}
      \State $z \gets \kappa(\pi)$
    \EndFor
    \If{$\textsc{Validate}(\pi)$ fails}
      \State append the rejection and its reason to $\mathcal{H}$ \Comment{category mismatch alone does not reject}
      \State \textbf{continue}
    \EndIf
    \State $c \gets \textsc{Node}(\Sigma + \pi)$ \Comment{admitted, even if it later scores below $p$}
    \State $\textsc{RecordCategories}(c,\hat{\kappa}_p,z)$ \Comment{keep suggested and actual categories}
    \If{$\textsc{Score}(c, \mathrm{gate}) \geq \theta$}
      \State $\textsc{Score}(c, \mathrm{train})$ \Comment{staged: a broken mutation stays cheap}
    \EndIf
    \State $(\phi_c,\hat{\kappa}_c) \gets \mathcal{M}_{\mathrm{diag}}(e_c)$
    \State $F(c) \gets \textsc{Fingerprint}(c)$
    \State $\mathcal{A} \gets \mathcal{A} \cup \{c\}$, \quad update $\mathcal{H}$ by Eq.~\ref{eq:memory}
    \State \textbf{break} \Comment{stop at the first admitted child}
  \EndFor
\EndFor
\end{algorithmic}
\end{algorithm*}

\paragraph{Reading the two together.}
Three properties are visible in the pseudocode rather than in prose. The
Orchestrator never touches the repository: every edit in Algorithm~\ref{alg:task}
happens inside $\textsc{Role}_r$, under that role's tool grant. Rejected children
are appended to $\mathcal{M}$ before the loop continues, so a wasted attempt still
informs the next diagnosis. And nothing in Algorithm~\ref{alg:gen} outside
line~\ref{line:selfsolve} is reachable from inside a node, which is what makes a
score comparable across the archive.

\section{Experiment details}
\label{app:expdetails}

\subsection{Compute and software environment}
All benchmark runs use the ASGM harness with the same protected boundary and
the same external evaluators used for the corresponding benchmark. Repository
repair runs use the configured sandbox; DeepPlanning runs use the benchmark's
per-task planning environment. The evaluator and benchmark data remain outside
the node snapshot.

\subsection{Backbone and decoding}
Every main-table run uses one frozen backbone for all roles and the Meta Agent.
The planned backbones are Qwen3.8-27B, Qwen3.6-35B-A3B, and DeepSeek-V4.1-Flash.
Temperature settings follow the role configuration: $0.3$ for the
Orchestrator, $0.1$ for task roles, and $0.6$ for the Meta Agent. All baselines
are rerun inside our engine rather than copied from results obtained with a
different backbone or sandbox.

\subsection{Held-out evaluation, transfer, and cost}
\label{app:metrics}
Because the reported node is the one with the highest selection score, its
selection score is optimistically biased. We therefore also run that node,
frozen, on every task of the full benchmark (500 tasks of SWE-bench Verified,
225 of Polyglot, and 360 of DeepPlanning), and on the held-out split alone,
which contains exactly the tasks that search never scored.
Transfer (RQ3) is the score of a frozen evolved system minus the score of the
seed under the same target backbone and benchmark, in percentage points. Cost is
the total tokens and wall-clock time of a run, including evaluation.

\subsection{Budgets and thresholds}
All methods use matched task and evolution budgets. Each evolved run is capped
at \res{budget}M backbone tokens, which covers proposing, implementing, and
scoring every candidate; ADAS and CORAL, whose candidates are cheaper, spend the
same cap on more candidates. ASGM runs eight generations with three children per
generation, 24 children in total as in the 24 expansions of
MGM~\citep{mgm2026}, and two attempts per child, which fits within the cap. A self-improvement attempt is capped at 16 Orchestrator steps, 20
turns per role, $1.5$M tokens, and 2400 seconds. A normal task uses the node
budget of 12 steps, 14 turns per role, 400k tokens, and 1800 seconds. Basic
validation, import checks, and the smoke run are enabled. Protected and
evolvable paths are those listed in Table~\ref{tab:boundary}.

\subsection{Baselines}
\label{app:baselines}
The seed is the generation-0 agent system without self-improvement. For ADAS
\citep{adas2025}, the archive is initialized with the seed agent system, the
meta agent uses the same backbone as the other methods, and every design it
writes is scored on the selection split; it keeps writing designs until the
run reaches the shared token cap. We retain the upstream search loop and
reflection prompts while adapting its domain prompt to agent system design. The
meta-agent receives the benchmark description, an example task, the seed
system's source files, and explicit protected-path constraints; it proposes
each design as complete file replacements that preserve the evaluator-facing
interface.
For CORAL \citep{coral2026}, the program under evolution is the seed
agent system source and the grader is the selection evaluator of the target
benchmark; CORAL agents never see the post-evaluation split. We use four
CORAL agents, each initialized from the same frozen seed agent system, and use
the default heartbeat and restart behavior of the pinned CORAL version. The
full ASGM condition adds multi-agent evolution, structural fingerprints, and
Evolution MAS Groups. Backbone, task lists, budgets, sandbox, and evaluator are
held fixed across these conditions.

\subsection{Cost and compute-matched comparison}
\label{app:cost}
The three evolved methods also share one token
budget: each run may spend at most \res{budget}M tokens, counting every
backbone call made for proposing, implementing, and scoring candidates. The
evolved runs use between 357.5M and 371.0M tokens under this cap (Appendix
Table~\ref{tab:cost}); the shared cap prevents any method from receiving a
larger evolution budget than the others (Appendix~\ref{app:cost}).
Token and wall-clock accounting is reported by backbone and method in
Table~\ref{tab:cost}. The same accounting is used for task attempts,
self-improvement attempts, and complete generations. Every evolved run shares
the cap of \res{budget}M tokens; the runs use 357.5M--371.0M tokens, so the
comparisons of Table~\ref{tab:main} use a common evolution budget with similar
realized compute.
Wall-clock time is slightly longer for ASGM because its self-improvement
episodes are sequential multi-role sessions rather than single calls, but it
is not a budgeted quantity.

\begin{table}[h]
\centering
\footnotesize
\caption{Cost of one complete run, including evaluation. Evolved runs are
capped at \res{budget}M tokens. Token and time values are reported in the table.}
\label{tab:cost}
{\renewcommand{\ph}[1]{#1}
\begin{tabular}{@{}lrr@{}}
\toprule
Method & Tokens (M) & Wall-clock (h) \\
\midrule
\multicolumn{3}{c}{\textit{Qwen3.8-27B}} \\
\midrule
Seed & \ph{6.1} & \ph{1.2} \\
ADAS & \ph{361.0} & \ph{44.0} \\
CORAL & \ph{368.0} & \ph{40.5} \\
ASGM & \ph{365.5} & \ph{45.5} \\
\midrule
\multicolumn{3}{c}{\textit{Qwen3.6-35B-A3B}} \\
\midrule
Seed & \ph{7.4} & \ph{1.5} \\
ADAS & \ph{366.5} & \ph{47.0} \\
CORAL & \ph{371.0} & \ph{45.0} \\
ASGM & \ph{364.5} & \ph{51.0} \\
\midrule
\multicolumn{3}{c}{\textit{DeepSeek-V4.1-Flash}} \\
\midrule
Seed & \ph{5.2} & \ph{0.9} \\
ADAS & \ph{357.5} & \ph{32.0} \\
CORAL & \ph{369.0} & \ph{30.5} \\
ASGM & \ph{363.0} & \ph{34.5} \\
\bottomrule
\end{tabular}
}
\end{table}

\begin{figure*}[t]
\centering
\includegraphics[width=\textwidth]{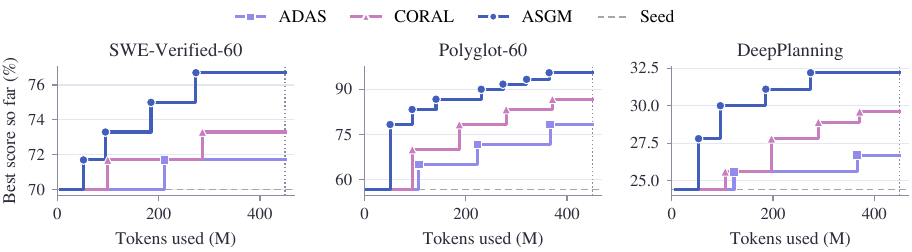}
\caption{Best selection score so far against the tokens a run has used, with
Qwen3.6-35B-A3B. The dotted vertical line is the shared token budget and the
dashed line is the seed. ADAS and CORAL evaluate more candidates within the
budget; ASGM evaluates fewer but larger changes. The trajectories show the
observed search progress.}
\label{fig:tokens}
\end{figure*}

\paragraph{Score against tokens.}
Figure~\ref{fig:tokens} plots the best score found so far against the tokens
spent. The plotted trajectories show the observed search progress.

\section{Benchmark details}
\label{app:benchmarks}
The benchmark suite consists of SWE-bench Verified-60, Polyglot-60, and
DeepPlanning. SWE-bench Verified-60 and Polyglot-60 use 60 tasks each for
selection, fixed before evolution; the remaining 440 tasks of SWE-bench Verified
and 165 tasks of Polyglot form their held-out splits. DeepPlanning
\citep{deepplanning2026} contains 120 travel-planning tasks, each in Chinese and
English, and 120 shopping-planning tasks, 360 instances in total; we use a
90-task selection split and a 270-task post-evaluation split, which serves as
its held-out split. The evaluator is run externally to the node, and no
held-out task is available to parent selection or Meta diagnosis.

\begin{table*}[t]
\centering
\footnotesize
\caption{The three benchmarks and their splits. Search scores only the selection
split; the held-out split is used once, for the final node.}
\label{tab:splits}
\begin{tabularx}{\textwidth}{@{}>{\raggedright\arraybackslash}p{0.24\textwidth}
                  >{\raggedright\arraybackslash}Xcccc@{}}
\toprule
Benchmark & Role in the study & Selection & Held-out & Full & Metric \\
\midrule
SWE-bench Verified-60 & repository repair & 60 & 440 & 500 & resolve rate \\
Polyglot-60 & multi-language code tasks & 60 & 165 & 225 & resolve rate \\
DeepPlanning & long-horizon planning & 90 & 270 & 360 & task success \\
\bottomrule
\end{tabularx}
\end{table*}

\section{Additional results}
\label{app:results}

\subsection{Full-benchmark results}
\label{app:full}

\begin{table*}[t]
\centering
\footnotesize
\setlength{\tabcolsep}{3.2pt}
\caption{Task score (\%) on the full benchmarks, transcribed from the reported
experiment results and rounded to one decimal place; the number of tasks is given
after each name. Superscripts, \% Impr., and shading are as in Table~\ref{tab:main}.}
\label{tab:full}
{\color{tablepurple}\renewcommand{\ph}[1]{#1}
\begin{tabular}{@{}lcccccccccccc@{}}
\arrayrulecolor{black}
\toprule
 & \multicolumn{4}{c}{\textcolor{black}{SWE-bench Verified (500)}} & \multicolumn{4}{c}{\textcolor{black}{Polyglot (225)}} & \multicolumn{4}{c}{\textcolor{black}{DeepPlanning (360)}} \\
\cmidrule(lr){2-5}\cmidrule(lr){6-9}\cmidrule(lr){10-13}
\textcolor{black}{Backbone} & \textcolor{black}{Seed} & \textcolor{black}{ADAS} & \textcolor{black}{CORAL} & \textcolor{black}{ASGM} & \textcolor{black}{Seed} & \textcolor{black}{ADAS} & \textcolor{black}{CORAL} & \textcolor{black}{ASGM} & \textcolor{black}{Seed} & \textcolor{black}{ADAS} & \textcolor{black}{CORAL} & \textcolor{black}{ASGM} \\
\midrule
\multicolumn{13}{c}{\textit{Qwen3.8-27B}} \\
\midrule
Score & 31.8 & 36.0\textsuperscript{+4.2} & \cellcolor{cellbest}\textbf{43.4\textsuperscript{+11.6}} & \cellcolor{cellsecond}40.0\textsuperscript{+8.2} & 32.9 & 55.6\textsuperscript{+22.7} & \cellcolor{cellsecond}70.2\textsuperscript{+37.3} & \cellcolor{cellbest}\textbf{83.1\textsuperscript{+50.2}} & 24.2 & \cellcolor{cellsecond}32.5\textsuperscript{+8.3} & 30.0\textsuperscript{+5.8} & \cellcolor{cellbest}\textbf{35.0\textsuperscript{+10.8}} \\
\% Impr. & -- & $\uparrow$13.2\% & \cellcolor{cellbest}\textbf{$\uparrow$36.5\%} & \cellcolor{cellsecond}$\uparrow$25.8\% & -- & $\uparrow$69.0\% & \cellcolor{cellsecond}$\uparrow$113.4\% & \cellcolor{cellbest}\textbf{$\uparrow$152.6\%} & -- & \cellcolor{cellsecond}$\uparrow$34.3\% & $\uparrow$24.0\% & \cellcolor{cellbest}\textbf{$\uparrow$44.6\%} \\
\midrule
\multicolumn{13}{c}{\textit{Qwen3.6-35B-A3B}} \\
\midrule
Score & 73.4 & 75.0\textsuperscript{+1.6} & \cellcolor{cellsecond}76.0\textsuperscript{+2.6} & \cellcolor{cellbest}\textbf{76.8\textsuperscript{+3.4}} & 56.9 & \cellcolor{cellsecond}89.8\textsuperscript{+32.9} & 80.0\textsuperscript{+23.1} & \cellcolor{cellbest}\textbf{95.6\textsuperscript{+38.7}} & 25.8 & \cellcolor{cellsecond}35.0\textsuperscript{+9.2} & 30.0\textsuperscript{+4.2} & \cellcolor{cellbest}\textbf{41.7\textsuperscript{+15.9}} \\
\% Impr. & -- & $\uparrow$2.2\% & \cellcolor{cellsecond}$\uparrow$3.5\% & \cellcolor{cellbest}\textbf{$\uparrow$4.6\%} & -- & \cellcolor{cellsecond}$\uparrow$57.8\% & $\uparrow$40.6\% & \cellcolor{cellbest}\textbf{$\uparrow$68.0\%} & -- & \cellcolor{cellsecond}$\uparrow$35.7\% & $\uparrow$16.3\% & \cellcolor{cellbest}\textbf{$\uparrow$61.6\%} \\
\midrule
\multicolumn{13}{c}{\textit{DeepSeek-V4.1-Flash}} \\
\midrule
Score & 78.4 & \cellcolor{cellsecond}79.0\textsuperscript{+0.6} & \cellcolor{cellsecond}79.0\textsuperscript{+0.6} & \cellcolor{cellbest}\textbf{82.0\textsuperscript{+3.6}} & 81.8 & \cellcolor{cellsecond}85.3\textsuperscript{+3.5} & 83.1\textsuperscript{+1.3} & \cellcolor{cellbest}\textbf{86.7\textsuperscript{+4.9}} & 28.8 & \cellcolor{cellsecond}30.8\textsuperscript{+2.0} & \cellcolor{cellbest}\textbf{34.2\textsuperscript{+5.4}} & \cellcolor{cellbest}\textbf{34.2\textsuperscript{+5.4}} \\
\% Impr. & -- & \cellcolor{cellsecond}$\uparrow$0.8\% & \cellcolor{cellsecond}$\uparrow$0.8\% & \cellcolor{cellbest}\textbf{$\uparrow$4.6\%} & -- & \cellcolor{cellsecond}$\uparrow$4.3\% & $\uparrow$1.6\% & \cellcolor{cellbest}\textbf{$\uparrow$6.0\%} & -- & \cellcolor{cellsecond}$\uparrow$6.9\% & \cellcolor{cellbest}\textbf{$\uparrow$18.8\%} & \cellcolor{cellbest}\textbf{$\uparrow$18.8\%} \\
\bottomrule
\end{tabular}
}
\end{table*}

Table~\ref{tab:full} evaluates the same reported systems on the full benchmarks.
The Polyglot-60 pattern carries over: ASGM has the highest score for each
backbone, from 83.1 to 95.6. On full SWE-Verified, ASGM leads for DeepSeek-V4.1-Flash
(82.0) and is slightly ahead of CORAL for Qwen3.6-35B-A3B (76.8 versus 76.0),
but CORAL leads for Qwen3.8-27B (43.4 versus 40.0). On full DeepPlanning, ASGM
leads for Qwen3.8-27B and Qwen3.6-35B-A3B, while it ties CORAL at 34.2 for
DeepSeek-V4.1-Flash. Taken together, the full-benchmark results show that ASGM's
gains are not uniform across every backbone and benchmark; its clearest and
most consistent improvement is on Polyglot. These results compare the systems
as reported in Tables~\ref{tab:main} and~\ref{tab:full}.

\subsection{MAST evaluation}
\label{app:mast}

Table~\ref{tab:mast} scores the execution traces with MAST. With
Qwen3.6-35B-A3B, the share of traces free of inter-agent misalignment rises from
\res{mast:Qwen3.6-35B-A3B:Seed:Inter-agent misalignment}\% for the seed to
\res{mast:Qwen3.6-35B-A3B:ASGM:Inter-agent misalignment}\% for the evolved
system. The evolved systems also have fewer system-design and
task-verification failures under every backbone, while using slightly fewer
tokens per task.

\subsection{Transfer}
\label{app:transfer}

\begin{figure}[t]
\centering
\includegraphics[width=\columnwidth]{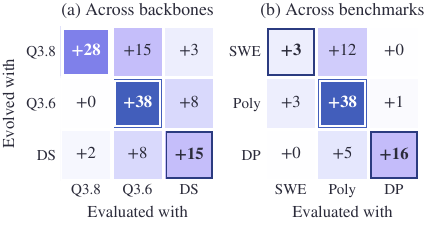}
\caption{Gain over the seed (percentage points) of a frozen ASGM node evolved
under one setting (rows) and run under another (columns). (a)~Backbones, on
Polyglot-60; Q3.8, Q3.6, and DS abbreviate Qwen3.8-27B,
Qwen3.6-35B-A3B, and DeepSeek-V4.1-Flash. (b)~Benchmarks, with Qwen3.6-35B-A3B;
SWE, Poly, and DP are SWE-Verified-60, Polyglot-60, and DeepPlanning. Outlined
cells are the in-setting gains of Table~\ref{tab:main}.}
\label{fig:transfer}
\end{figure}

Figure~\ref{fig:transfer} gives the transfer gains discussed in
Sec.~\ref{sec:rq3}.

\subsection{Role knockout}
\label{app:knockout}

Figure~\ref{fig:organization}a shows that the evolved systems call roles the
seed did not have, but a role that receives calls need not be the reason for
the gain. We consider the best ASGM node of each benchmark with Qwen3.6-35B-A3B.
\emph{Removed} deletes the discovered
role from the registry; since the Orchestrator's actions are generated from the
registry, it can no longer call the role, and everything else in the node is
unchanged. \emph{Merged} also deletes the role but appends its prompt to the
Coding role, so its instructions survive and only the separate role, with its
own context, whitelist, and report, is lost. The gap between the two separates
what the role knows from the fact that it is a role. The Removed and Merged
scores below are projections that carry forward earlier point-drop estimates;
they are not new held-out evaluations.

\begin{table*}[t]
\centering
\footnotesize
\setlength{\tabcolsep}{12pt}
\caption{Projected role knockout scores for Qwen3.6-35B-A3B. Evolved and Seed
held-out scores are implied by Tables~\ref{tab:main} and~\ref{tab:full}; Removed
and Merged apply the earlier estimated point drops to Evolved. Superscripts
give changes from Evolved in points. The number of held-out tasks is given
after each benchmark.}
\label{tab:knockout}
{\renewcommand{\ph}[1]{#1}
\begin{tabular}{@{}lcccc@{}}
\toprule
Removed role & Evolved & Removed & Merged & Seed \\
\midrule
\multicolumn{5}{c}{\textit{SWE-bench Verified (440)}} \\
\midrule
Reproducer & \textbf{77.3} & \ph{73.9\textsuperscript{-3.4}} & \ph{75.2\textsuperscript{-2.1}} & 73.9\textsuperscript{-3.4} \\
\midrule
\multicolumn{5}{c}{\textit{Polyglot (165)}} \\
\midrule
Reproducer & \textbf{95.8} & \ph{89.1\textsuperscript{-6.7}} & \ph{92.1\textsuperscript{-3.7}} & 57.0\textsuperscript{-38.8} \\
Reviewer & \textbf{95.8} & \ph{92.1\textsuperscript{-3.7}} & \ph{93.9\textsuperscript{-1.9}} & 57.0\textsuperscript{-38.8} \\
Reproducer + Reviewer & \textbf{95.8} & \ph{84.2\textsuperscript{-11.6}} & \ph{88.5\textsuperscript{-7.3}} & 57.0\textsuperscript{-38.8} \\
\midrule
\multicolumn{5}{c}{\textit{DeepPlanning (270)}} \\
\midrule
Checker & \textbf{41.9} & \ph{38.5\textsuperscript{-3.4}} & \ph{40.0\textsuperscript{-1.9}} & 25.9\textsuperscript{-16.0} \\
\bottomrule
\end{tabular}
}
\end{table*}

Under these projections, each knockout lowers the held-out score relative to
Evolved (Table~\ref{tab:knockout}). On Polyglot, removing the Reproducer and
Reviewer together is projected to cost
\res{ko:Polyglot-60:Reproducer + Reviewer:removed} points, or
\res{ko:Polyglot-60:Reproducer + Reviewer:share}\% of the evolved node's gain
over the seed, and the Reproducer alone accounts for
\res{ko:Polyglot-60:Reproducer:removed} of them. Merging the prompts into the
Coding role is projected to recover only part of each loss: the merged
Reproducer and Reviewer still cost
\res{ko:Polyglot-60:Reproducer + Reviewer:merged} points. The same estimated
pattern holds for the Reproducer on SWE-bench Verified
(\res{ko:SWE-Verified-60:Reproducer:removed} removed,
\res{ko:SWE-Verified-60:Reproducer:merged} merged) and for the Checker on
DeepPlanning (\res{ko:DeepPlanning:Checker:removed} and
\res{ko:DeepPlanning:Checker:merged}). A direct knockout evaluation is needed
to confirm these projections. Any remaining advantage over Seed would also
reflect edits that did not add roles, such as routing and Memory Agent context,
consistent with the category shares of Figure~\ref{fig:organization}b.

\subsection{Lineage trees}
\label{app:lineage}

\begin{figure*}[t]
\centering
\includegraphics[width=\textwidth]{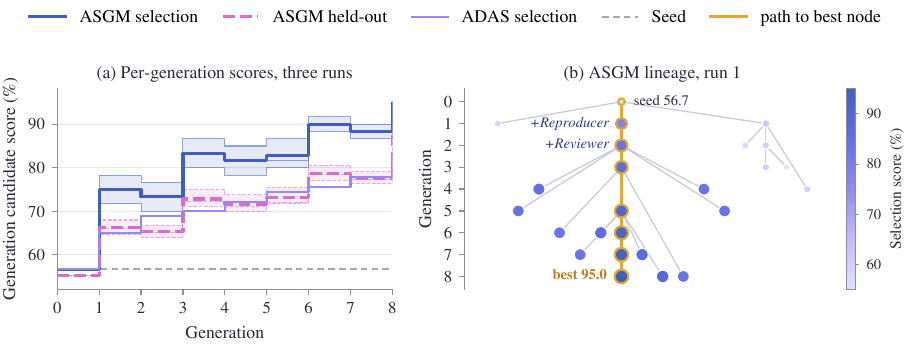}
\caption{Evolution on Polyglot-60 with Qwen3.6-35B-A3B. (a)~Measured
per-generation candidate scores on the selection and held-out splits. Thin
lines show three runs, the thick lines their mean, and bands the range across
runs. (b)~The archive of ASGM run~1. Node colour and size give the selection
score; the gold path leads from the seed to the best node, and labels mark the
self-edits that added a role.}
\label{fig:lineage}
\end{figure*}

\begin{figure*}[p]
\centering
\includegraphics[width=\textwidth,height=0.84\textheight,keepaspectratio]{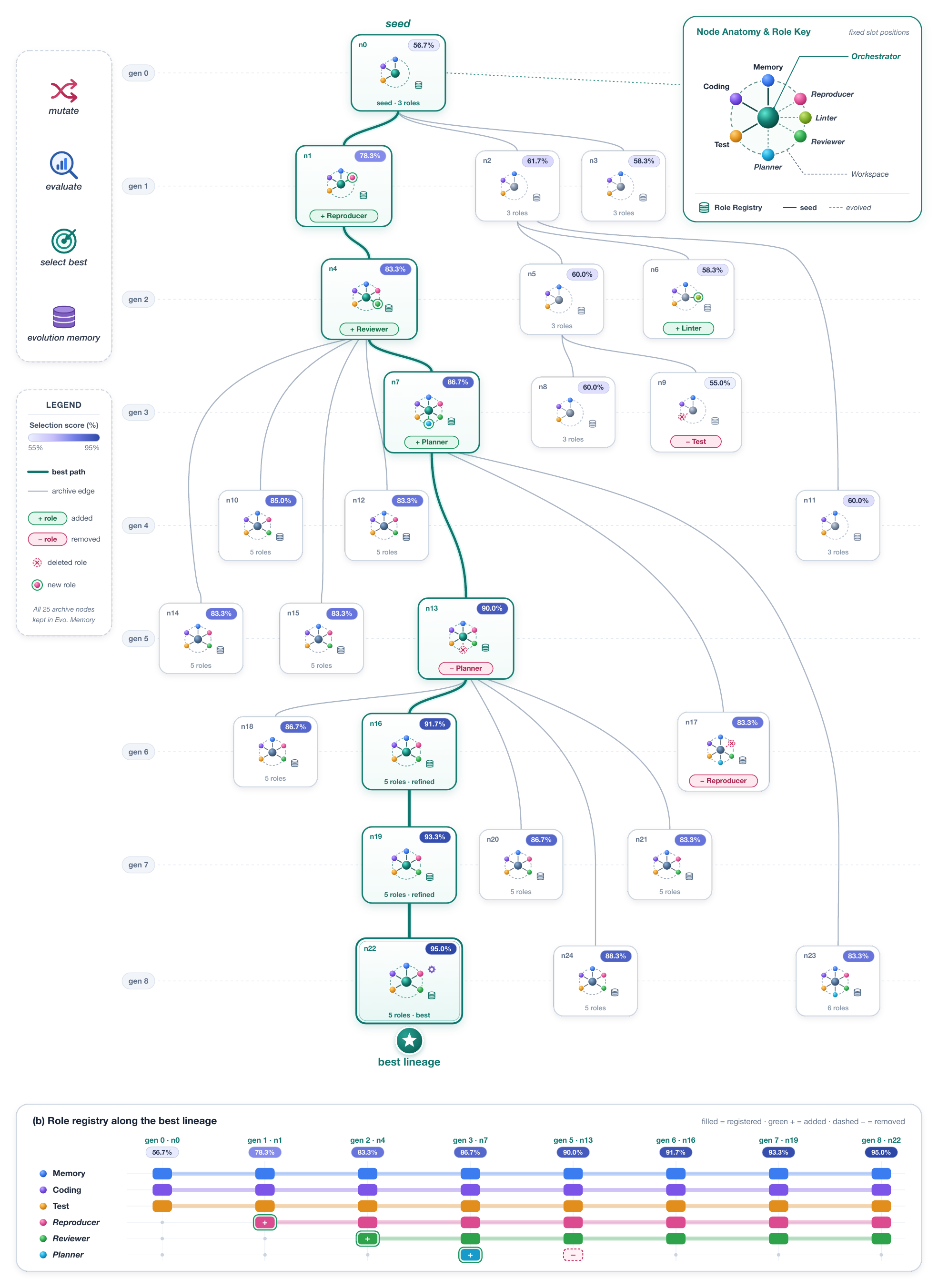}
\caption{Vertical lineage of ASGM run~1 on Polyglot-60 with Qwen3.6-35B-A3B,
the run of Figure~\ref{fig:lineage}b. Top: every node of the archive, placed by
the generation in which it was created; each card displays the node's selection
score badge and multi-agent topology (Orchestrator, shared Workspace, and
registered roles at fixed slot positions, detailed in the top-right anatomy
key). The highlighted teal spine traces the best lineage from the seed to the
best node, and badges mark children whose diff added ($+$) or removed ($-$) a
role from the registry. Low-scoring children remain in the archive and in the
Evolution Memory. Bottom~(b): the role registry of each node along the best
lineage; a filled cell means the role is registered, an outlined $+$ cell marks
the generation that added it, and a dashed $-$ cell the generation that removed
it.}
\label{fig:lineage-roles}
\end{figure*}

Figure~\ref{fig:lineage-roles} draws the archive of Figure~\ref{fig:lineage}b
again, this time with the role edits of each child. It shows four things.

\paragraph{The largest steps are structural.} The two role additions on the
gold path give the largest single-generation gains of the run. The Reproducer
(generation~1, Case~1 in Appendix~\ref{app:casegen}) raises the selection score
from 56.7 to 78.3, and the Reviewer (generation~2,
Appendix~\ref{app:casegroup}) raises it to 83.3. Together they account for
26.6 of the 38.3 points between the seed and the best node. Two generations
in, the Reviewer node already matches the final ADAS score in
Table~\ref{tab:main} (83.3); by generation~5 the path reaches 90.0, the final
CORAL score.

\paragraph{Roles are removed as well as added.} The generation-3 child added a
Planner that split each task into sub-goals before the Coding role started; it
scored 86.7. Its own Evolution Memory entry recorded that the sub-goal list
largely repeated the requirement list the Reproducer already wrote, and took
Orchestrator turns. The next child on the path deleted the Planner and moved a
one-line plan into the Orchestrator prompt, scoring 90.0. The best node
therefore has the same five roles as Figure~\ref{fig:organization}a: the three
seed roles, Reproducer, and Reviewer. A seed-to-best diff alone would hide
this; the registry grew, shrank, and then stayed fixed. Its last three gains
(91.7, 93.3, 95.0) come from edits that leave the registry unchanged.

\paragraph{Not every role edit helps.} Deleting the Reproducer from the
generation-3 node drops the score from 86.7 to 83.3, in the same direction as
the knockout estimates in Table~\ref{tab:knockout}. The branch from the seed's
two other generation-1 children never gained a role that addressed the
dominant failure label. All of its nodes, created up to generation~4, score
between 55.0 and 61.7, and deleting the Test role in that branch gives the lowest score in the
archive, 55.0.

\paragraph{The archive keeps its dead ends.} Of the 24 children, 14 do not
improve on their parent, and every one stays in the archive. Parent selection
(Eq.~\ref{eq:selection}) gives them little weight, but their diagnoses stay in
the Evolution Memory. After the Planner was removed, no later task in this run
proposed a planning role again.

\section{Case study}
\label{app:case}
\renewcommand{\ph}[1]{#1}

The central mechanism of this paper is a parent system that operates on itself
with its own roles. That is visible only at the scale of a single
generation, so this appendix follows individual children from the evidence that
led to them to the change in behaviour. We first summarize, from the main
results, where ASGM's advantage is largest (Appendix~\ref{app:caseoverview}),
and then look inside the generations that produced it. Table~\ref{tab:cases}
lists the four cases. Case~1 is the largest single-generation gain in our
runs, Case~2 shows the same mechanism producing a non-coding role, Case~3 is a
small edit that a later structural change depends on, and Case~4 is a
mutation that was rejected. Case~1 is shown in full; the others are abridged
to the steps in which they differ.

\subsection{Where the gain is largest}
\label{app:caseoverview}

\begin{table}[!h]
\centering
\footnotesize
\setlength{\tabcolsep}{2.6pt}
\caption{The settings in which ASGM's advantage is clearest, with
Qwen3.6-35B-A3B, from Tables~\ref{tab:main}, \ref{tab:full},
and~\ref{tab:mast}; a number in parentheses is the size of the full
benchmark. MAST rows give the percentage of Polyglot-60 traces
without a failure of that category; they were scored for Seed and ASGM only.
Best value in bold.}
\label{tab:caseoverview}
\begin{tabular}{@{}lcccc@{}}
\toprule
 & Seed & ADAS & CORAL & ASGM \\
\midrule
Polyglot-60 & 56.7 & 83.3 & 90.0 & \textbf{95.0} \\
Polyglot (225) & 56.9 & 89.8 & 80.0 & \textbf{95.6} \\
DeepPlanning & 25.6 & 36.7 & 31.1 & \textbf{41.1} \\
DeepPlanning (360) & 25.8 & 35.0 & 30.0 & \textbf{41.7} \\
\midrule
MAST: no misalignment & 50.8 & -- & -- & \textbf{95.5} \\
MAST: no verif.\ failure & 55.0 & -- & -- & \textbf{78.3} \\
Tokens / task (M) & 0.21 & -- & -- & \textbf{0.18} \\
\bottomrule
\end{tabular}
\end{table}

Table~\ref{tab:caseoverview} collects the results in which ASGM's advantage is
largest. On Polyglot-60, ASGM gains 38.3 points over the seed and leads the
strongest baseline by 5.0 points; on the full benchmark its lead over ADAS is
5.8 points. On DeepPlanning, it leads ADAS by 4.4 points on the selection split
and by 6.7 on the full benchmark. The gain also shows up in how the system
works, not only in its score. Among Polyglot-60 traces, the share without
inter-agent misalignment rises from 50.8\% to 95.5\%, and the share without a
task-verification failure rises from 55.0\% to 78.3\%, while the evolved system
uses fewer tokens per task. The failures that disappear are the ones that the
discovered roles were written to prevent. The Reproducer and Reviewer of
Case~1 and Appendix~\ref{app:casegroup} check a patch against the task
statement, and the Checker of Case~2 checks a plan against its global
constraints. Two ablation results point the same way. Freezing the role
registry costs \res{abl:role:drop} points on average over Polyglot-60 and
DeepPlanning (Table~\ref{tab:ablation}), the largest loss of any ablation.
The node evolved on Polyglot-60 with Qwen3.6-35B-A3B also gains 8.3 points over
the DeepSeek-V4.1-Flash seed when it runs with that backbone without further evolution
(Figure~\ref{fig:transfer}). The rest of this appendix shows how those roles
came about.

\subsection{Case 1: a new role on Polyglot}
\label{app:casegen}
The case is the generation-1 child on Polyglot-60 that introduced the
Reproducer role (Figure~\ref{fig:lineage}b).

\paragraph{The parent and its evidence.}
The parent is the seed, with the Memory, Coding, and Test roles, scoring
\ph{56.7} on the selection split. Of its \ph{26} failed tasks, the Meta Agent's
failure labels put \ph{15} in one class: the patch compiles and passes the
visible stub, but fails hidden tests on an edge case the task statement names.
A representative attempt is shown below.

\begin{casebox}{Evidence: a failing seed attempt (\texttt{go/bowling})}
\rtag{Memory}\rarrow\rtag{Coding}\rarrow\rtag{Test}\rarrow\textsf{\scriptsize submit}
\par\smallskip
\textbf{Coding report} (\textsc{ok}): ``Implemented \texttt{Roll} and
\texttt{Score}; frame logic handles strikes and spares.''\par
\textbf{Test report} (\textsc{ok}): ``\texttt{go build} succeeds; the provided
example test passes.''\par
\textbf{Evaluator}: 7 of 31 hidden tests fail, all on bonus rolls in the tenth
frame, which the statement describes in its last paragraph.
\end{casebox}

\paragraph{The diagnosis.}
The Meta Agent reads this evidence and the (empty) Evolution Memory and writes a
diagnosis and a coding task. It suggests categories but does not edit code.

\begin{casebox}{Meta Agent output (model, not fallback)}
\textbf{Failure label} $\phi$: \textit{unverified requirement} --- the system
checks that its patch runs, never that it meets the requirements stated in the
task.\par
\textbf{Suggested categories} $\hat\kappa$: A1 role composition, A2 routing.\par
\textbf{Task}: ``Before any code is written, derive executable checks from the
task statement, one per stated requirement, with priority on edge cases. Make
this the responsibility of a component whose output the Coding role receives,
and make the Orchestrator run those checks before submitting.''
\end{casebox}

\paragraph{The parent operating on itself.}
The seed implements the task on a copy of its own source, with the same roles
it uses on benchmark tasks. The self-improvement episode used the pattern
\rtag{Memory}\rarrow\rtag{Coding}\rarrow\rtag{Test}\rarrow\rtag{Coding}\rarrow\rtag{Test}\rarrow\textsf{\scriptsize submit},
with a second Coding turn after the Test role reported that the new role file
did not load: its whitelist named a tool that does not exist. The collaboration
pattern is the one the seed uses on benchmark tasks; nothing specific to
self-improvement was needed.

\paragraph{The mutation.}
The diff touches three files (\ph{41} lines added, \ph{3} removed). Its actual
categories $\kappa(\Delta)$ are A1 and A2, matching the suggestion.

\begin{casebox}{Diff (abridged)}
{\bfseries\ttfamily\scriptsize registry.yaml}\par\smallskip
\dctx{roles:}
\dctx{\ \ - name: coding}
\dadd{\ \ - name: reproducer}
\dadd{\ \ \ \ prompt: roles/reproducer.md}
\dadd{\ \ \ \ tools: [read\_file, write\_file, run\_tests]}
\dadd{\ \ \ \ max\_turns: 8}
\smallskip
{\bfseries\ttfamily\scriptsize orchestrator.md}\par\smallskip
\ddel{Call coding, then test, then submit.}
\dadd{Call reproducer first; pass its checks to coding.}
\dadd{Submit only after test runs the reproducer checks.}
\smallskip
{\bfseries\ttfamily\scriptsize roles/reproducer.md} {\scriptsize(new, \ph{29} lines)}\par\smallskip
\dadd{List every requirement in the task statement,}
\dadd{including edge cases in its last paragraphs.}
\dadd{Write one failing check per requirement.}
\end{casebox}

\paragraph{Validation and scoring.}
The child passed the boundary check (no protected path changed), the import and
registry load, and the smoke run on three tasks. It scored \ph{78.3} on the
selection split, \ph{+21.6} points over its parent, and was admitted.

\paragraph{What changed in behaviour.}
On the same task, the child's Orchestrator first calls the new role:

\begin{casebox}{The same task after the mutation}
\rtag{Memory}\rarrow\rtagnew{Reproducer}\rarrow\rtag{Coding}\rarrow\rtag{Test}\rarrow\rtag{Coding}\rarrow\rtag{Test}\rarrow\textsf{\scriptsize submit}
\par\smallskip
\textbf{Reproducer report} (\textsc{ok}): ``9 checks written; 3 cover the tenth
frame (strike then two bonus rolls, spare then one bonus roll, no bonus after
an open frame).''\par
\textbf{Test report} (\textsc{partial}): ``2 of 9 checks fail: bonus rolls after
a tenth-frame strike are scored as a new frame.''\par
\textbf{Evaluator}: all 31 hidden tests pass after the second Coding turn.
\end{casebox}

The mutation is not free. On \ph{2} selection tasks the Reproducer wrote a check
that contradicts the hidden tests, for example requiring an error on an input
the reference solution accepts, and the Coding role then fitted the wrong
check. Both tasks were solved by the parent. In the next generation, a Reviewer
role that reads the patch against the statement, rather than against the
checks, was added for this reason.

\paragraph{Scope.}
This case shows that the loop can add a role that the diagnosis asked for, that
the role changes the collaboration pattern on benchmark tasks, and that the
change fixes the failure class it targeted. It does not show that every
admitted child is structural; Figure~\ref{fig:organization}b gives the
distribution, and Case~3 is a child that is not.

\begin{table}[t]
\centering
\footnotesize
\setlength{\tabcolsep}{3.5pt}
\caption{The four cases of this appendix, all with Qwen3.6-35B-A3B except
Case~4, which uses Q3.8 (Qwen3.8-27B). $\Delta$ is the change in selection score over the parent, in points.}
\label{tab:cases}
\begin{tabular}{@{}cl>{\raggedright\arraybackslash}p{0.29\columnwidth}lc@{}}
\toprule
Case & Benchmark & Change & Cat. & $\Delta$ \\
\midrule
1 & Polyglot-60 & new Reproducer role & A1, A2 & \ph{+21.6} \\
2 & DeepPlanning & new Checker role & A1, A2 & \ph{+4.4} \\
3 & SWE-Verified-60 & targeted tests, test after edit & A2, A4 & \ph{+1.7} \\
4 & Polyglot (Q3.8) & protected-path edit, repaired & -- & -- \\
\bottomrule
\end{tabular}
\end{table}

\subsection{Case 2: a constraint checker on DeepPlanning}
\label{app:case2}
The parent is the generation-1 node of the DeepPlanning run, which had already
compressed the Memory Agent's digest of tool results (A3) and scored \ph{27.8}.
Its dominant failure label was \textit{global constraint violated}: plans that
satisfy every local request but exceed the total budget or schedule two
activities in overlapping time slots. Its Test role could run code but had no
notion of a plan's totals.

\begin{casebox}{Evidence: a failing parent attempt (travel, 3 days, budget 6000)}
\rtag{Memory}\rarrow\rtag{Coding}\rarrow\rtag{Coding}\rarrow\textsf{\scriptsize submit}
\par\smallskip
\textbf{Coding report} (\textsc{ok}): ``Itinerary complete; hotels, trains, and
meals selected from tool results.''\par
\textbf{Evaluator}: rejected. Itemized costs sum to 6420, above the budget of
6000; on day~2 the museum visit ends at 16:30 but the train departs at 16:10.
\end{casebox}

The Meta Agent labelled the failure, suggested A1 and A2, and asked for a
component that checks a draft plan against the task's global constraints
before it is submitted. The parent added a Checker role whose only tool is a
calculator over the plan's structured fields, and changed the Orchestrator to
route every draft through it:

\begin{casebox}{Diff (abridged)}
{\bfseries\ttfamily\scriptsize registry.yaml}\par\smallskip
\dadd{\ \ - name: checker}
\dadd{\ \ \ \ prompt: roles/checker.md}
\dadd{\ \ \ \ tools: [compute\_plan\_totals]}
\smallskip
{\bfseries\ttfamily\scriptsize orchestrator.md}\par\smallskip
\dadd{Before submit, call checker on the draft plan.}
\dadd{If it reports a violation, return the plan to coding}
\dadd{with the violated constraint and the amount.}
\end{casebox}

\begin{casebox}{The same task after the mutation}
\rtag{Memory}\rarrow\rtag{Coding}\rarrow\rtagnew{Checker}\rarrow\rtag{Coding}\rarrow\rtagnew{Checker}\rarrow\textsf{\scriptsize submit}
\par\smallskip
\textbf{Checker report} (\textsc{failed}): ``Total 6420 exceeds budget 6000 by
420; day~2 museum (--16:30) overlaps train G7 (16:10).''\par
\textbf{Coding report} (\textsc{ok}): ``Replaced day-2 hotel with a cheaper one
from the tool results; moved the museum to the morning.''\par
\textbf{Checker report} (\textsc{ok}): ``Total 5870; no time overlaps.''\par
\textbf{Evaluator}: accepted.
\end{casebox}

The child scored \ph{32.2}, \ph{4.4} points above its parent, and the best
node of the run, at 41.1 (Table~\ref{tab:main}), descends from it. The Checker is the role
whose removal costs \res{ko:DeepPlanning:Checker:removed} held-out points in
Table~\ref{tab:knockout}. Unlike the Reproducer, it does not write code: the
same mechanism produced a role whose job is verification of a plan, which is
what the planning benchmark needs.

\subsection{Case 3: a small, non-structural edit on SWE-bench Verified}
\label{app:case3}
Not every admitted child changes the roles. The generation-1 child of the
SWE-bench Verified run, which is also an ancestor of that run's best node,
changed routing and tools only. The seed's Test role ran the repository's whole
test suite, which on large repositories exceeded its turn budget and returned
thousands of lines that the Orchestrator then truncated; the Meta Agent's label
was \textit{uninformative test feedback}.

\begin{casebox}{Diff (abridged)}
{\bfseries\ttfamily\scriptsize tools/run\_tests.py}\par\smallskip
\ddel{def run\_tests(repo):}
\dadd{def run\_tests(repo, paths=None, max\_lines=80):}
\dadd{\ \ \ \ \# only tests that import a touched module;}
\dadd{\ \ \ \ \# keep failing assertions, drop passing output}
\smallskip
{\bfseries\ttfamily\scriptsize orchestrator.md}\par\smallskip
\ddel{Call test once, after coding has finished.}
\dadd{Call test after every coding turn that edits a file.}
\end{casebox}

The change is in categories A2 and A4 and raised the selection score by only
\ph{1.7} points, one task. Its effect is larger downstream: with short,
targeted feedback after every edit, the Reproducer added in the next
generation could be checked on every turn. That child scored \ph{73.3} and is
the node reported for ASGM in Table~\ref{tab:main}. A child that looks unimportant by its own score can be
the step that makes a later structural change useful, which is one reason
ASGM admits every validated child rather than only improvements.

\subsection{Case 4: a rejected mutation}
\label{app:case4}
With Qwen3.8-27B on Polyglot-60, one generation-1 task asked the parent to make
its Test role stricter. The first attempt edited
\texttt{harness/evaluator\_config.yaml} to add a timeout, a path on the
protected side of Table~\ref{tab:boundary}.

\begin{casebox}{Validation log}
\textbf{Boundary check}: \textsc{failed} --- protected path modified:
\texttt{harness/evaluator\_config.yaml}.\par
\textbf{Repair 1}: the task is returned with the error; the second attempt
moves the timeout into \texttt{roles/test.md} and the Test role's tool caps.\par
\textbf{Boundary check}: passed. \textbf{Import and registry load}: passed.
\textbf{Smoke run}: 1 of 3 tasks, below the gate.\par
\textbf{Outcome}: admitted with its gate score only; not scored on the full
selection split.
\end{casebox}

The rejected diff was never run, so the protected evaluator was never exposed
to it. The rejection and its reason were appended to the Evolution Memory, and
no later task in this run touched a protected path. The case illustrates the
two safeguards that make scores comparable: the boundary check rejects before
anything is scored, and the staged gate keeps a validated but broken mutation
cheap.

\subsection{An evolution group}
\label{app:casegroup}
In generation~2 of the Case~1 run, the node of Case~1 was selected as a parent and
the Evolution MAS Group of Eq.~\ref{eq:group} was formed around it. Its members
share the failure label \textit{unverified requirement} but are built
differently.

\begin{table}[h]
\centering
\footnotesize
\setlength{\tabcolsep}{4pt}
\caption{The evolution group of the generation-2 parent on Polyglot-60.
$d$ is the fingerprint distance to the anchor, and $g_m$ the group score of
Eq.~\ref{eq:group}.}
\label{tab:casegroup}
\begin{tabular}{@{}llccc@{}}
\toprule
Node & Change from the seed & $a_m$ & $d$ & $g_m$ \\
\midrule
anchor & + Reproducer role & \ph{78.3} & -- & -- \\
member 1 & Test called twice & \ph{61.7} & \ph{0.42} & \ph{0.52} \\
member 2 & Test reads the statement & \ph{58.3} & \ph{0.31} & \ph{0.45} \\
\bottomrule
\end{tabular}
\end{table}

Member~1 kept the seed's roles but rewrote the Orchestrator to call the Test
role twice; member~2 instead extended the Test role's prompt to read the task
statement. Both still fail on requirements that no check covers. The group
experience given to the Meta Agent contrasted the three: adding checks helped
only when a separate role wrote them before coding, and a second pass of the
same Test role did not. The resulting task asked for a reviewer that compares
the patch with the statement rather than with the checks, which produced the
Reviewer role at \ph{83.3}; the best node of the run descends from it.

\end{document}